\documentclass[10pt,twocolumn,letterpaper]{article}
\usepackage{preprint,paralist}
\definecolor{linkblue}{rgb}{0.21,0.49,0.74}
\newcommand{\papertitle}{Cross-Subject Visual Brain Decoding from Unlabeled Sessions}
\usepackage[pagebackref,breaklinks,colorlinks,allcolors=linkblue,hypertexnames=false]{hyperref}
\hypersetup{pdftitle={\papertitle},pdfauthor={Shen Xu, Hui Chen, Vikas Singh}}
\usepackage[capitalize]{cleveref}
\crefname{section}{Sec.}{Secs.}
\Crefname{table}{Table}{Tables}
\crefname{table}{Tab.}{Tabs.}
\newcommand{\KL}{\mathrm{KL}}
\newcommand{\R}{\mathbb{R}}
\title{\papertitle}
\author{Shen Xu\textsuperscript{2,*}\qquad Hui Chen\textsuperscript{1,*}\qquad Vikas Singh\textsuperscript{1}\\[5pt]
\small \textsuperscript{1}University of Wisconsin--Madison\qquad \textsuperscript{2}Peking University\\
\small \textsuperscript{*}Equal contribution.}
\begin{document}
\maketitle
\begin{abstract}
Visual brain decoding seeks to identify the image that was shown to a person from their EEG recording.
When given a fixed image dataset, we can train a model on EEG recordings with known image identities/indices.
But the accuracy of such a model often drops for a new person (not in the training dataset).
We study whether we can correct the performance of the model using only the new person's unlabeled recordings.
In the standard setting, we combine repeated recordings to obtain one response per gallery image,
but the associations to the corresponding EEG measurements are not known.
If several responses favor the same image, we know these decisions cannot all be right.
We fit one ``correction'' across all of the person's responses, allowing several possible image targets for each response.
We then use the known image frequencies to adjust the predictions jointly.
On THINGS-EEG2, we find that this simple idea improves Top-1 retrieval by about $30$ percentage points while keeping the trained encoders fixed.
A short encoder update then further improves the performance.
We also find improvements across research-grade EEG, MEG and consumer-grade EEG in $200$-way retrieval using the unlabeled test session.
On THINGS-EEG2, the correction also improves responses excluded from fitting by about $26$ percentage points, with the frequency adjustment turned off.
Finally, decoding the same $40$ queries improves by more than $15$ percentage points as we increase the number of available responses from $40$ to $200$ responses, keeping the encoders and gallery fixed.
Our construction outperforms the comparison methods on all three benchmarks.
\end{abstract}
\section{Introduction}

The general problem of visual brain decoding seeks to recover information about the visual stimuli (a scene or image that a person is looking at)
from recordings of their brain activity~\cite{Kay_2008,Nishimoto_2011}. Our interest here is in a narrower version of this problem with electroencephalography (EEG) data.
Consider a setting where a person is shown an image while we simultaneously record their EEG measurements.
Now, given the EEG recording and a gallery of candidate images, we want to be able to identify which specific image evoked the measured EEG response.
There is growing interest in this problem, in part due to excitement around brain--computer interfaces (BCI)~\cite{Dohle_2025}.
Most current solutions embed images and EEG measurements in a shared space~\cite{Wu_2025_CVPR,ICLR2026_c5506f15}.
For example, we can take a pretrained vision model (say, CLIP~\cite{pmlr-v139-radford21a}), which will put each
image at some position in an embedding space.
We train a model to put each EEG recording in that same space, ideally close to the embedding of its corresponding image
(and far from the points of other images~\cite{ICLR2024_d0865cbe,NEURIPS2024_ba5f1233}).
To decode a recording, we return the nearest image in this space.
The model can be learned from data from many participants, where each person has viewed many images with known identities~\cite{Gifford_2022,NEURIPS2024_ba5f1233}.

\begin{figure}[b]
\centering
\includegraphics[width=0.97\linewidth]{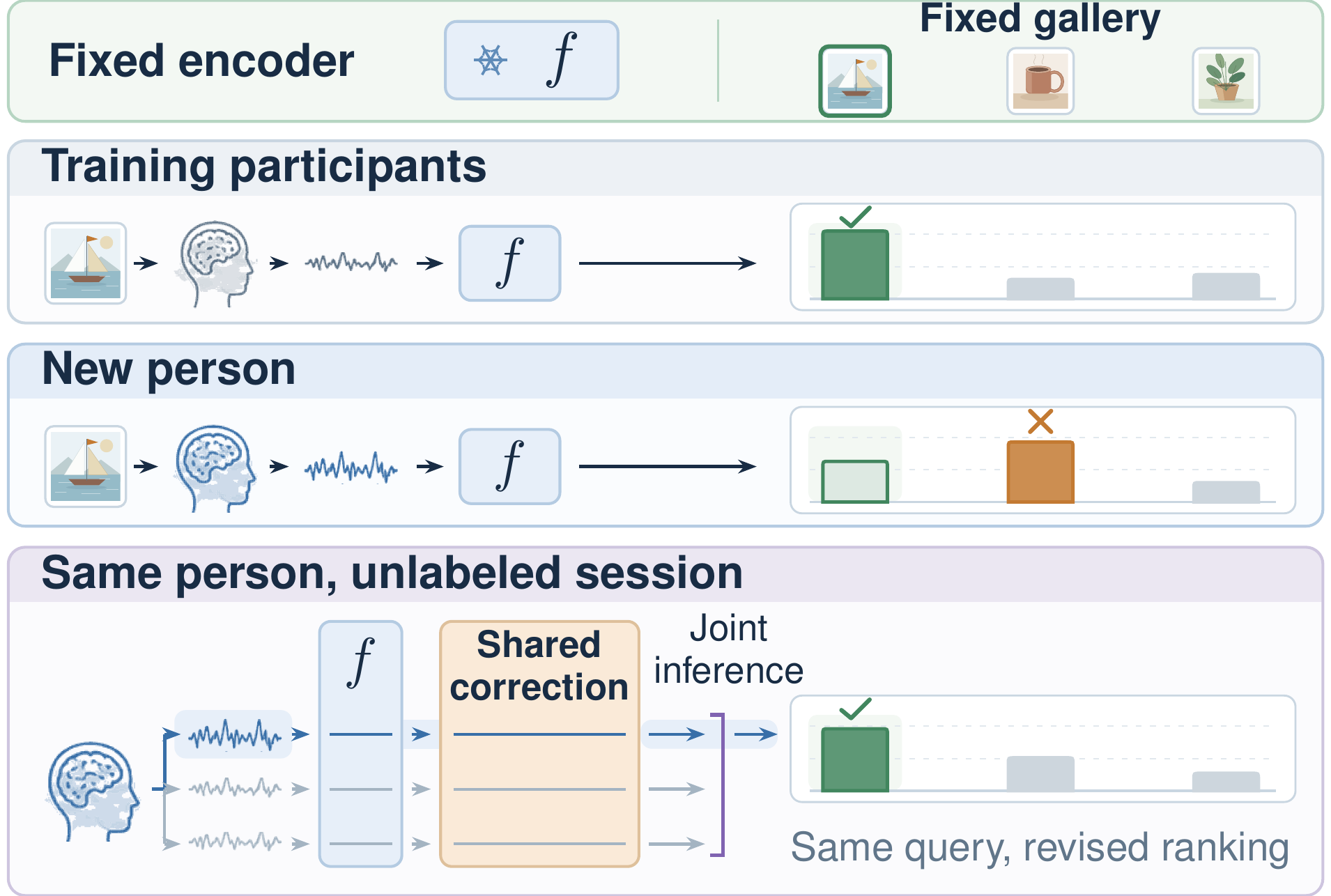}
\caption{\textbf{Decoding for a new person.} The viewed image (green outline) can rank differently across people. Below, the same blue query joins other unlabeled responses (pale traces), which contribute to a shared correction and joint inference. The encoder and gallery stay fixed. Scores are schematic.}
\label{fig:overview}
\end{figure}

\paragraph{How to decode for a new/unseen person?}
The setting described above gets more challenging when we want to use the model for a participant it has {\em not} seen in the training data.
Two individuals will look at the same image and produce different EEG measures.
Now, some portion of the difference is physical, e.g., skull shape and the placement of the electrodes will vary from one person to the other~\cite{Ignatiadis_2022}.
But another important issue is how the image is perceived by the individual.
While we can expect some images to evoke similar responses (e.g., a cute puppy), when shown an image of a spider different individuals' responses can be quite different~\cite{Norberg_2013}.
So, the accuracy can drop quite a bit.
For example, such a decoder (trained on other participants) finds the correct image (among 200) for only about 11\% of a new person's recordings,
using a standard global embedding of each image (\cref{tab:structured_ablations}).

If we had labeled recordings from the new participant, there are simple strategies, e.g., training the model on their data~\cite{pmlr-v235-scotti24a,D_fossez_2023}.
Another solution is to keep the backbone fixed and fit a person-specific ``correction'' to its output, e.g., a linear map.
For each labeled recording, the corrected output should be at the embedding of the corresponding image.
We model this adjustment with {\em one map shared by all of this person's recordings}.
Unfortunately, a labeled session for every new user is slow, and avoiding this is highly desirable.
Ideally, we want to estimate the correction using {\em only the new person's unlabeled recordings}.
Typically, the person views each of the 200 gallery images several times. Grouping and aggregating these repetitions gives us 200 responses, one per image~\cite{ICLR2024_d0865cbe,NEURIPS2024_ba5f1233}.
We know the candidate image embeddings, but which response belongs to which image is unknown.
So fitting the correction also requires estimating the target of each response.

\paragraph{Using the unlabeled session.}
We see right away that this is a chicken-and-egg problem: to fit the correction we need the targets. But to find the targets we need the correction.
The trained model still ranks the true image near the top for many responses of the new person, suggesting that a modest correction may help (\cref{fig:overview}, middle, \cref{tab:structured_ablations}).
Now consider an individual response on its own. Several small corrections could, in theory, each move it close to some gallery image. From one response, we cannot know which of them is correct.
But the same correction is applied to all 200 responses for this individual (\cref{fig:overview}, bottom).
So each response contributes evidence for the same restricted fit against the known gallery.
The image frequencies give us a further check: when many responses favor the same image, we know that these decisions cannot all be correct (each image accounts for one response).
The collection can thus inform the correction {\em and} the individual image decisions.
Widely used decoders for this task make these decisions {\em one response at a time}~\cite{ICLR2024_d0865cbe,NEURIPS2024_ba5f1233}.
This is needed when a response must be decoded as soon as it arrives. But when the responses of a session are all available together,
why not use them jointly to estimate how this person's encodings should be interpreted?

\paragraph{Learning the correction without targets.}
Learning without labels is, of course, studied well beyond brain decoding~\cite{wang2021tent,pmlr-v119-liang20a}, including alignment between embedding spaces~\cite{jha2026harnessinguniversalgeometryembeddings,Schnaus_2025_CVPR}.
Two strategies are possible.
We can shift and rescale the person's encodings to match the mean and spread of the image gallery. But these statistics are unchanged by permuting the image identities, so they leave the pairing unresolved~\cite{pmlr-v267-shrestha25a}.
Alternatively, we can guess an image for each response and fit the correction to those guesses.
The model may then fit its own mistakes and repeat them, commonly known as confirmation bias~\cite{Arazo_2020}.
Here, most first guesses are wrong, and they collect on a few images that score highly for many responses~\cite{conneau2017word}.
The question is how to use the whole session and the known gallery without letting early mistakes steer the correction.

\paragraph{Estimating the correction.}
We begin by keeping the trained encoders fixed and restricting the correction fitted to their outputs.
The missing targets can remain uncertain: weights over candidate images give us a fitting target for each response, while the known frequencies help prevent many responses from claiming the same image.
Blind equalization offers a useful recipe for ordering these operations~\cite{proakis2008digital,johnson1998blind}.
In communications, a ``receiver'' observes signals distorted by a channel and knows which symbols could have been sent (but not which symbol produced each observation).
It can first use known symbol statistics to obtain an initial correction, then refine that correction using provisional symbol decisions.
Here, the image gallery plays the role of the known symbol set, and the person's encodings are the observations to be corrected.
This suggests starting with gallery statistics that need no image identities, then fitting one shared correction using soft image assignments across the session.
The resulting assignments can subsequently supervise a limited encoder update.

Recall that fitting transformations with uncertain correspondences is very familiar from registration and unpaired embedding alignment~\cite{Myronenko_2010,pmlr-v89-grave19a}.
Here, paired source training already gives us cross-modal coordinates. We are just asking
how much the unlabeled session helps us correct their interpretation for a new person, before changing the encoder. Our {\bf contributions} are:
\begin{inparaenum}[\bfseries(i)]
\item We develop a session-decoding procedure that estimates a shared correction for a new person against a known image gallery. The construction uses uncertain image targets and known candidate frequencies while keeping the source encoders fixed, followed by limited refinement.
\item Experiments on research-grade EEG, MEG and consumer-grade EEG show gains across all three settings~\cite{Gifford_2022,Hebart_2023,xu2025alljoined16mmilliontrialeegimagedataset}. With a source model using two encoders and spatial image features, session-based correction and inference raise THINGS-EEG2 Top-1 from about $41\%$ to $70\%$, and encoder refinement reaches $74\%$ (\cref{tab:structured_ablations}). Source training excludes the test subject and test images. Evaluation uses the unlabeled test collection transductively. A correction fitted to $160$ responses improves retrieval on $40$ disjoint responses of the same person against the same
  image gallery, with frequency correction disabled.
  Separately, enlarging the collection from $40$ to $200$ responses improves decoding of the same $40$ included responses by about $17$ percentage points on THINGS-EEG2 (\cref{fig:readout_evidence}).
\end{inparaenum}

\section{Decoding an unlabeled session}

\begin{figure*}[t]
\centering
\includegraphics[width=0.97\textwidth]{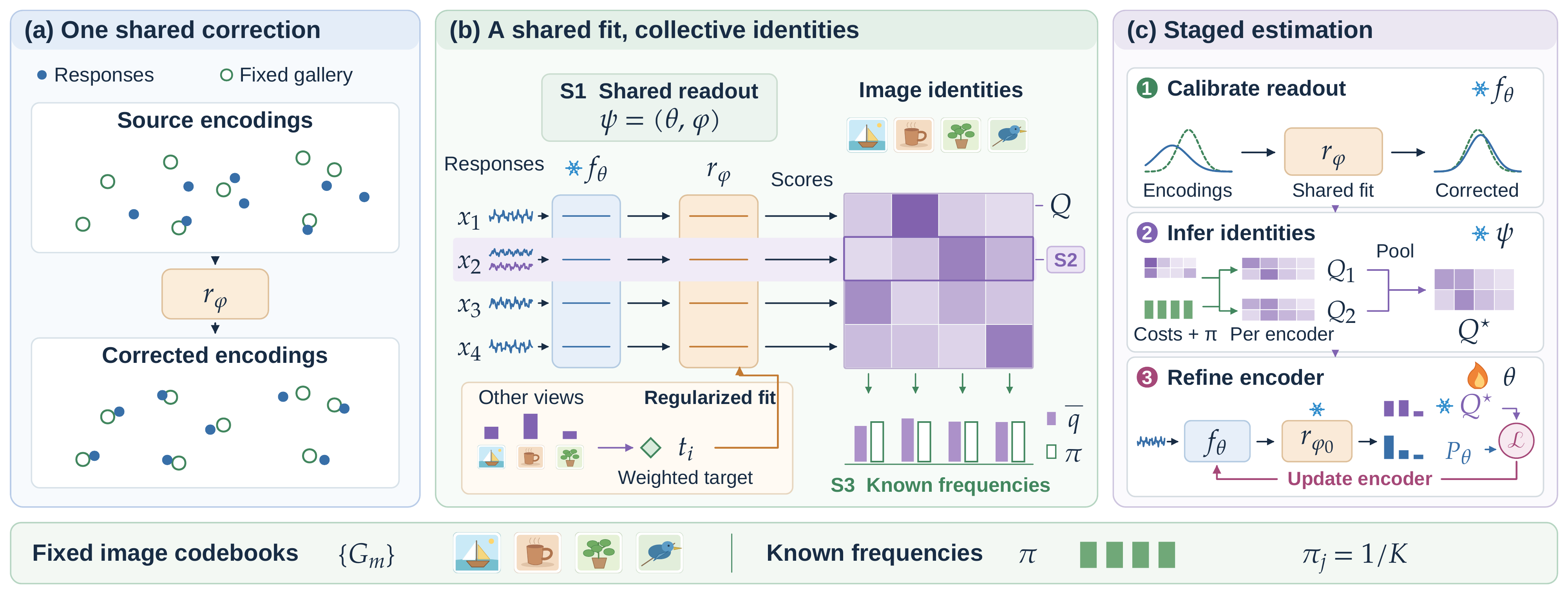}
\caption{\textbf{One shared correction from an unlabeled session.}
(a) Correct response encodings against a fixed image gallery.
(b) Responses share a readout (S1), views share an identity (S2), and assignments use known image frequencies (S3).
Other-view proposals provide weighted targets for the shared fit.
(c) Calibrate with fixed encoders, infer and pool image weights into $Q^\star$, then refine the encoders.
Refinement holds targets fixed within each block and the initial correction $r_{\phi_0}$ fixed inside the loss (Sec.~\ref{sec:consolidation}).
Snowflakes mark fixed quantities and the flame marks encoder updates. Graphics are schematic, with view and encoder indices simplified.}
\label{fig:joint_identification_framework}
\end{figure*}

Consider a new participant's EEG session. We have $N$ responses $x_i$ and a gallery of $K$ images with fixed embeddings $g_j\in\R^d$, where $d$ is the embedding dimension. A source encoder $f_\theta$ will place response $i$ at $h_i=f_\theta(x_i)$. We begin with one encoder and keep its parameters $\theta$ fixed. Let $y_i$ be the index of the image that produced response $i$. In our protocol, $N=K=200$ and each image accounts for one response, so the image frequencies $\pi_j=1/K$ are known. Repeated recordings of the same stimulus are grouped before aggregation. These groups are available, but their associations with the gallery images are not known.
Estimating a transformation with unknown correspondences is widely studied \cite{Myronenko_2010,pmlr-v89-grave19a}. We use this construction for session decoding: repeated views propose uncertain targets for a shared correction, and the acquisition frequencies constrain the subsequent image assignments (\cref{fig:session_mechanism}). \Cref{fig:joint_identification_framework} summarizes the full procedure.

\subsection{Fitting the correction}
\label{sec:readout_view}

If the image identities were known, fitting a correction would be easy. For response $i$, the target would be $g_{y_i}$. Writing vectors as rows, we can fit an affine correction $h_iA+b$, with $A\in\R^{d\times d}$ and $b\in\R^d$, by solving
\begin{equation}
\min_{A,b}\;\frac{1}{2N}\sum_i\|h_iA+b-g_{y_i}\|^2+\Omega(A),
\end{equation}
where $\Omega$ restricts the change from the identity map. We fit the same $A$ and $b$ across responses. The penalty is useful because the map has many parameters relative to the number of responses.

Without labels, the gallery still gives us all the possible targets. Suppose we assign nonnegative weights $Q_{ij}$ to these candidates, with $\sum_jQ_{ij}=1$. For example, a response might place weight on both the sailboat and the plant in \cref{fig:overview}. Its fitting target is then the weighted embedding $t_i=\sum_jQ_{ij}g_j$, shown in \cref{fig:session_mechanism}a. With these weights fixed, the squared-distance fit reduces to a fit toward $t_i$, as in soft-correspondence registration~\cite{Myronenko_2010} (Supp.~\ref{app:affine}). We can therefore use the same shared correction while keeping several image identities possible. The issue is how to obtain useful weights before that correction has been fitted.

We begin with a shift and rescaling that require no target identities. We can compute the mean and coordinate-wise standard deviation of the person's encodings without knowing which image produced any of them. The gallery and its known frequencies give us the corresponding image statistics. We shift and rescale each coordinate to match the gallery statistics, computed before normalization. This initializes location and scale without resolving the associations (Supp.~\ref{app:geometry}). Normalization and fitting can later change these statistics.

After this initialization, we need image weights for the shared fit. A repeated recording of the same stimulus can propose a target for another recording. So we form different ``views'' of each response. We use $V=3$ views: an aggregate of all repetitions ($v=0$), and aggregates of two disjoint halves ($v=1,2$). All three have the same unknown image identity. We encode each view, match its statistics to the gallery separately, and normalize it to unit length. Below, $h_{vi}$ and $g_j$ denote the normalized response and image vectors used in the fit, and $G$ stacks the image vectors as rows.

For view $u$, we can compute provisional weights $Q^0_{u,ij}\propto\pi_j\exp(-E^0_{u,ij}/\tau_{\mathrm{cal}})$, normalized over images. Here $E^0$ is simply a cosine-based cost, so images closer to the response receive more weight. The temperature $\tau_{\mathrm{cal}}>0$ controls how concentrated the weights are. We use cross-domain similarity local scaling (CSLS)~\cite{conneau2017word}, a candidate-density adjustment, to reduce the preference for images close to many responses. The precise centering/score calculation are in Supp.~\ref{app:implementation}.

The two half views will exchange proposals, and the full view just uses their average:
\begin{equation}
\begin{aligned}
\tilde Q_{0i}&=\tfrac12(Q^0_{1,i}+Q^0_{2,i}),\\
\tilde Q_{1i}&=Q^0_{2,i},\qquad \tilde Q_{2i}=Q^0_{1,i}.
\end{aligned}
\end{equation}
Neither half will propose its own targets. The proposals can be wrong,
and we do not assume that the overlapping full and half views are independent.

With these proposals fixed, we can fit the correction. We can stack the $VN$ response vectors into $X$, and their proposed weights into $\tilde Q$. Then $\tilde QG$ contains one weighted image target for every response view. Let $\mu_X$ be the mean row of $X$ and $\mu_G=\sum_j\pi_jg_j$ the gallery mean. We set $b=\mu_G-\mu_XA$, so the corrected mean agrees with the gallery mean, and fit
\begin{equation}
\min_A\;\frac{1}{2VN}\big\|X^cA-\tilde QG^c\big\|_F^2+\Omega(A),
\label{eq:affine}
\end{equation}
where $X^c=X-\mathbf{1}\mu_X$, $G^c=G-\mathbf{1}\mu_G$, $\mathbf{1}$ is an all-ones column vector, and $\|\cdot\|_F$ is the Frobenius norm. Each response contributes a residual to the same fit. The mean constraint uses the known gallery frequencies even when the proposals assign different frequencies to the images.

\subsection{Regularizing the correction}

Sharing $A$ does not prevent overfitting, especially when the responses span only part of the embedding space. We restrict both deviation from the source representation and contraction toward uncertain targets.
Uncertain targets also create a reason to restrict contraction. Consider the limiting case where every proposal assigns the prior weights $\pi$ to the images. Every target then equals the gallery mean, so $\tilde QG^c=0$. Without a penalty, $A=0$ makes the residual in \eqref{eq:affine} zero: all corrected responses collapse to that mean. A small fitting error would then tell us little about image identity.
Following the log-determinant regularization used to prevent degenerate transforms~\cite{Ravishankar_2013}, we add an identity anchor and use
\begin{equation}
\begin{aligned}
\Omega(A)={}&\frac{\lambda}{2}\|A-I\|_F^2\\
&+\frac{\lambda}{2}\sum_k\big(\sigma_k(A)^2-1-2\log\sigma_k(A)\big),
\end{aligned}
\label{eq:correction_penalty}
\end{equation}
where $\lambda>0$ and $\sigma_k(A)>0$ are the singular values. The first term discourages deviation from the identity. Each summand in the second term is smallest at $\sigma_k=1$ and grows without bound as $\sigma_k$ approaches zero or becomes large. We thus penalize both collapse and excessive stretching. The corrected points in \cref{fig:session_mechanism}a need not reach their targets, because the fit balances these penalties against the residuals across all responses.
This limits deformation without guaranteeing correct identities. The fixed-target fit has a closed-form global minimizer using the singular-value construction of~\cite{Ravishankar_2013}, here with an identity anchor and mean constraint (Supp.~\ref{app:affine}). We fit it once per encoder state, keeping proposals fixed (Supp.~\ref{app:implementation} has details on $\lambda$ etc).

\subsection{Decoding responses jointly}

\begin{figure}[t]
\centering
\includegraphics[width=0.97\linewidth]{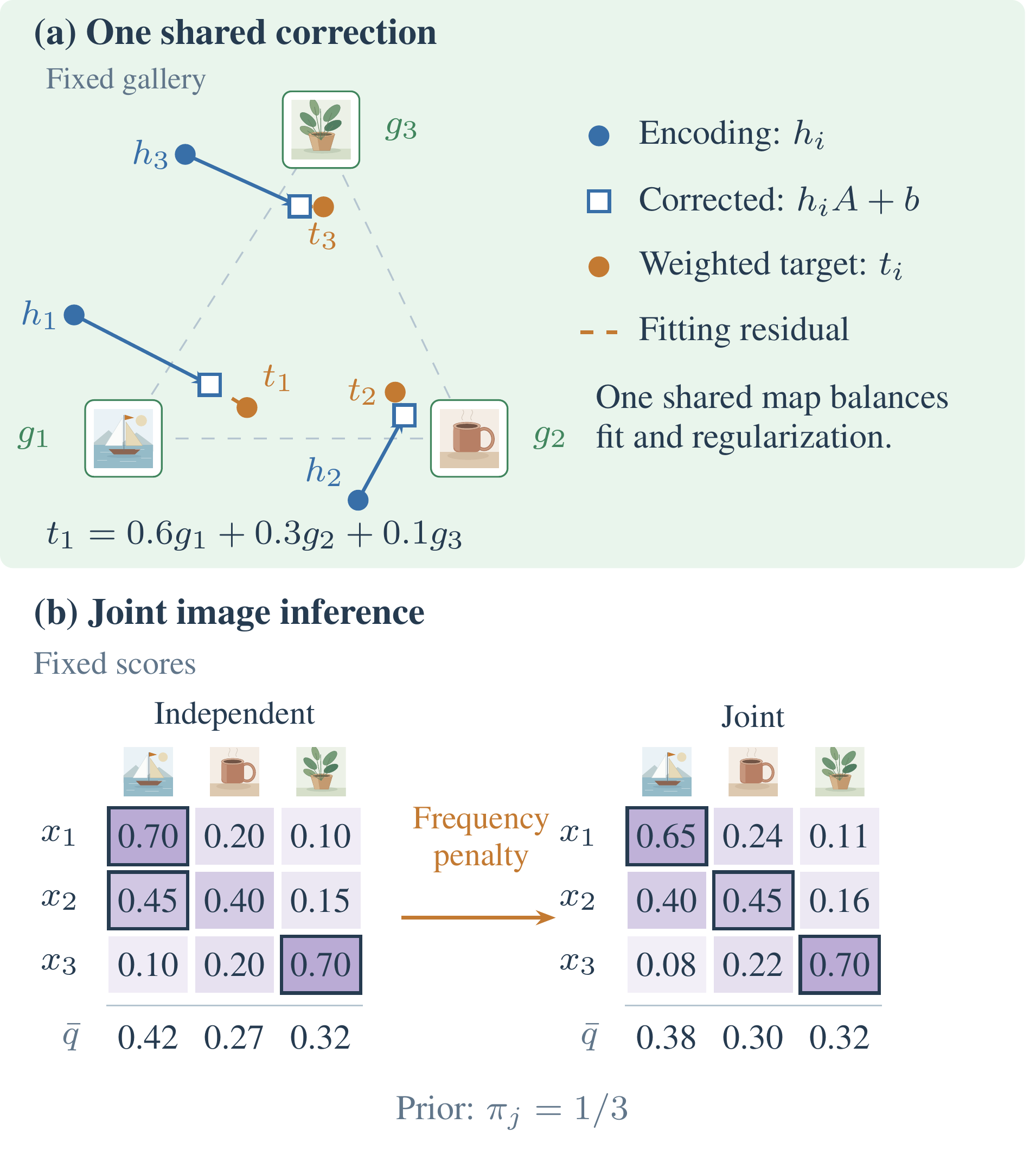}
\caption{\textbf{Shared correction, then joint image inference.}
(a) One regularized affine map fits targets proposed by other views.
(b) With corrected scores fixed, the illustrative weights solve
\eqref{eq:assignment} with $\beta/\varepsilon=0$ (independent) or $1$ (joint).
Outlines mark row maxima. Mean weights $\bar q$ approach the
prior $\pi$ without enforcing equality.}
\label{fig:session_mechanism}
\end{figure}

Suppose that several corrected responses favor the sailboat. Each decision may be plausible on its own, but the known frequency tells us how often this image occurs in the session (\cref{fig:session_mechanism}b). Choosing each response's best image independently can assign it much more often than the protocol allows. To use this information, let $E_{ij}$ be the corrected cost of assigning response $i$ to image $j$, computed by averaging the cosine-based costs over views, with the same candidate-density adjustment. Let $Q_{ij}$ now denote the image weights to be inferred from these corrected costs. The average $\bar q_j=\frac1N\sum_iQ_{ij}$ measures how much of the session is assigned to image $j$. We call this its occupancy and compare it with the known frequency $\pi_j$. Whereas the CSLS adjustment uses neighborhood geometry, occupancy measures the image weights actually assigned across responses.

Let $\mathcal U=\{Q\in\R_+^{N\times K}:Q\mathbf1_K=\mathbf1_N\}$ contain the nonnegative matrices with unit row sums. We use entropy-regularized transport with a relaxed image marginal~\cite{NIPS2013_af21d0c9,Chizat_2018}:
\begin{equation}
\begin{aligned}
\min_{Q\in\mathcal U}\;&\frac1N\sum_{i,j}Q_{ij}E_{ij}
+\frac{\varepsilon}{N}\sum_i\KL(Q_i\,\|\,\pi)\\
&+\beta\,\KL(\bar q\,\|\,\pi).
\end{aligned}
\label{eq:assignment}
\end{equation}
Here $\KL(q\,\|\,\pi)=\sum_jq_j\log(q_j/\pi_j)$ is the Kullback--Leibler divergence. The transport matrix $Q/N$ has fixed row sums $1/N$. Its column sums $\bar q$ are penalized rather than fixed. The first term favors images that fit each response. The second keeps the weights soft, with $\varepsilon>0$ controlling their concentration. The last term is what couples the responses: if several of them place weight on the same image, all contribute to its occupancy. The strength $\beta\ge0$ controls how closely this occupancy follows the known frequencies. It is a soft penalty, so the inferred weights need not use each image exactly once.

The effect on an individual response is particularly simple. The solution has the form
\begin{equation}
\hat Q_{ij}\propto\pi_j e^{-E_{ij}/\varepsilon-\gamma_j},
\qquad
\gamma_j=\frac{\beta}{\varepsilon}\log\frac{\bar q_j}{\pi_j},
\label{eq:offsets}
\end{equation}
with normalization over images and $\bar q$ computed from $\hat Q$. An image used more often than expected has a positive offset $\gamma_j$, lowering its weight for every response. So the decision for one response depends on the other responses through one offset per candidate image. For finite costs, positive $\pi$ and $\varepsilon>0$, \eqref{eq:assignment} is strictly convex and has a unique solution. We obtain the offsets jointly by a Newton solver on the dual (Supp.~\ref{app:fixed_point} and \ref{app:infomax}).
Balanced optimal transport~\cite{NIPS2013_af21d0c9} can instead enforce $\bar q=\pi$ exactly. We use the soft penalty so its strength can be reduced, or set to zero when applying an estimated correction to other responses whose image frequencies are unknown. We compare the two choices in \cref{sec:ablation_studies} (full results in Supp.~\ref{app:readout_controls}).

\paragraph{Multiple encoders.}
Several source encoders can provide different evidence about the same response. We apply the correction and assignment procedure separately to each encoder $m$, using its own image embeddings $g_{mj}$ and obtaining weights $\hat Q_{m,ij}$. Their embedding spaces may differ, but candidate $j$ refers to the same image in every space. We combine their image weights by logarithmic opinion pooling~\cite{NIPS1997_59f51fd6}, the normalized geometric mean,
\begin{equation}
Q^\star_{ij}=\frac{\prod_m\hat Q_{m,ij}^{\omega_m}}
{\sum_k\prod_m\hat Q_{m,ik}^{\omega_m}},
\qquad \omega_m\ge0,\quad\sum_m\omega_m=1.
\label{eq:consensus}
\end{equation}
We use two encoders with equal weights and rank the images by $Q^\star_{ij}$. We therefore combine the assignments after estimating them separately in each encoder space. In general, this gives different weights from first averaging the costs and solving one assignment problem (Supp.~\ref{app:consensus_proof}). Up to this point, all encoder parameters have remained fixed.

\subsection{Refining the encoders}
\label{sec:consolidation}

The session estimates can also provide targets for a limited update of the source encoders. Each response now has image weights $Q^\star_i$ obtained after correction and collective inference. We use these soft targets for self-training~\cite{Arazo_2020}, with the cross-entropy also used in knowledge distillation~\cite{hinton2015distillingknowledgeneuralnetwork}.

For encoder $m$, let $P_{m,vij}(\theta_m)$ be its predicted probability of image $j$ from view $v$. We compute these probabilities from centered, unit-normalized encodings and gallery embeddings, using a cosine softmax with temperature $\tau_s$ and a fixed correction. The update minimizes the soft-target cross-entropy
\begin{equation}
\mathcal L_m(\theta_m)=-\frac1N\sum_i\sum_va_v\sum_j
Q^\star_{ij}\log P_{m,vij}(\theta_m),
\end{equation}
with equal view weights $a_v=1/V$.

We use short blocks of encoder updates, holding the target weights fixed within each block. We keep the correction inside the training loss fixed at its estimate before the first block. After each block, we refit the correction to the updated encodings and recompute the collective assignments. These refreshed estimates provide the next block's targets and, after the final block, the image rankings. Our experiments use $48$ updates in total. The exact schedule and fixed parameters are given in Supp.~\ref{app:implementation}.
\section{Experiments}

We test whether the rest of a person's session helps us decode an individual response. We first keep the trained encoders fixed and measure the improvement. We then check whether the correction helps on other responses and whether more session context improves the same queries. Finally, we look at which decisions change and how many repetitions we need.

\begin{table}[t]
\caption{Cross-subject zero-shot 200-way retrieval on three datasets. Top-1 and Top-5 accuracy (\%) are reported. Higher is better. Best results are in bold.}
\label{tab:cszs_main}
\centering
\small
\setlength{\tabcolsep}{3pt}
\begin{tabular}{@{}lrrrrrr@{}}
\toprule
& \multicolumn{2}{c}{\shortstack{\textbf{THINGS-}\\\textbf{EEG2}~\cite{Gifford_2022}}}
& \multicolumn{2}{c}{\shortstack{\textbf{THINGS-}\\\textbf{MEG}~\cite{Hebart_2023}}}
& \multicolumn{2}{c}{\shortstack{\textbf{Alljoined-}\\\textbf{1.6M}~\cite{xu2025alljoined16mmilliontrialeegimagedataset}}} \\
\cmidrule(lr){2-3}\cmidrule(lr){4-5}\cmidrule(lr){6-7}
Method & Top-1 & Top-5 & Top-1 & Top-5 & Top-1 & Top-5 \\
\midrule
BraVL~\cite{Du_2023} & 5.8 & 17.4 & 1.0 & 6.6 & 2.1 & 8.4 \\
NICE~\cite{ICLR2024_d0865cbe} & 8.8 & 27.3 & 3.0 & 9.0 & 4.1 & 15.2 \\
ATM-S~\cite{NEURIPS2024_ba5f1233} & 11.8 & 33.7 & 2.4 & 8.4 & 4.6 & 16.2 \\
UBP~\cite{Wu_2025_CVPR} & 12.4 & 33.4 & 2.9 & 10.8 & 4.3 & 15.3 \\
AlignVis~\cite{pmlr-v267-rajabi25a} & 19.2 & 46.6 & 3.1 & 12.0 & 7.1 & 23.0 \\
BrainHiVE~\cite{ICLR2026_c5506f15} & 20.0 & 44.1 & 5.4 & 15.2 & 5.9 & 18.1 \\
MindAlign~\cite{chen2026mindalignbridgingeegvision} & 15.1 & 39.3 & 2.9 & 12.4 & 6.7 & 20.4 \\
SATTC~\cite{Huang_2026_CVPR} & 14.8 & 38.4 & 1.6 & 6.5 & 2.1 & 8.9 \\
\midrule
\textbf{Ours} & \textbf{73.8} & \textbf{95.4} & \textbf{17.9} & \textbf{40.1} & \textbf{22.2} & \textbf{49.3} \\
\bottomrule
\end{tabular}
\end{table}
\begin{table}[t]
\caption{Ablation studies: Top-1/Top-5 accuracy (\%). (a) Mean aggregation and cosine retrieval. Global/spatial references use CLIP/SigLIP~2. (b,c) Same source encoders and image embeddings and three robust views. Aff./Mass: affine correction/occupancy penalty. Steps: encoder updates. (c) Frozen encoders. Bold: reference configurations.}
\label{tab:structured_ablations}
\centering
\footnotesize
\setlength{\tabcolsep}{0.5pt}
\renewcommand{\arraystretch}{0.90}
\setlength{\aboverulesep}{0.30ex}
\setlength{\belowrulesep}{0.45ex}
\begin{tabular*}{\linewidth}{@{\extracolsep{\fill}}lcccrrrrrr@{}}
\toprule
& \multicolumn{3}{c}{Configuration}
& \multicolumn{2}{c}{\shortstack{\textbf{THINGS-}\\\textbf{EEG2}~\cite{Gifford_2022}}}
& \multicolumn{2}{c}{\shortstack{\textbf{THINGS-}\\\textbf{MEG}~\cite{Hebart_2023}}}
& \multicolumn{2}{c}{\shortstack{\textbf{Alljoined-}\\\textbf{1.6M}~\cite{xu2025alljoined16mmilliontrialeegimagedataset}}} \\
\cmidrule(lr){2-4}\cmidrule(lr){5-6}\cmidrule(lr){7-8}\cmidrule(lr){9-10}
Setting & Aff. & Mass & Steps & Top-1 & Top-5 & Top-1 & Top-5 & Top-1 & Top-5 \\
\midrule
\multicolumn{10}{@{}l}{\textit{(a) Source initialization}} \\
CNN / global & $\times$ & $\times$ & 0 & 11.4 & 34.1 & 2.1 & 8.5 & 4.2 & 14.5 \\
CNN / spatial & $\times$ & $\times$ & 0 & 33.8 & 66.2 & 6.5 & 19.3 & 8.3 & 26.7 \\
CNN + CBraMod & $\times$ & $\times$ & 0 & 41.5 & 74.1 & 6.6 & 21.0 & 12.2 & 35.3 \\
\midrule
\multicolumn{10}{@{}l}{\textit{(b) Correction, inference and encoder refinement}} \\
Source cosine & $\times$ & $\times$ & 0 & 41.1 & 74.8 & 6.1 & 21.0 & 12.9 & 36.9 \\
No affine map & $\times$ & $\checkmark$ & 48 & 68.0 & 91.4 & 15.3 & 36.8 & 22.4 & 49.3 \\
No mass corr. & $\checkmark$ & $\times$ & 48 & 68.3 & 92.9 & 16.1 & 37.5 & 19.9 & 47.7 \\
No refinement & $\checkmark$ & $\checkmark$ & 0 & 70.2 & 92.0 & 16.3 & 37.4 & 21.0 & 47.6 \\
\textbf{Full pipeline} & $\checkmark$ & $\checkmark$ & 48 & \textbf{73.8} & \textbf{95.4} & \textbf{17.9} & \textbf{40.1} & \textbf{22.2} & \textbf{49.3} \\
\midrule
\multicolumn{10}{@{}l}{\textit{(c) Combining frozen encoders}} \\
CNN only & $\checkmark$ & $\checkmark$ & 0 & 59.7 & 87.0 & 12.5 & 31.3 & 14.9 & 37.5 \\
CBraMod only & $\checkmark$ & $\checkmark$ & 0 & 61.3 & 87.4 & 11.9 & 30.5 & 19.1 & 45.5 \\
\textbf{CNN + CBraMod} & $\checkmark$ & $\checkmark$ & 0 & \textbf{70.2} & \textbf{92.0} & \textbf{16.3} & \textbf{37.4} & \textbf{21.0} & \textbf{47.6} \\
\bottomrule
\end{tabular*}
\end{table}
\begin{figure}[t]
\centering
\includegraphics[width=0.97\linewidth]{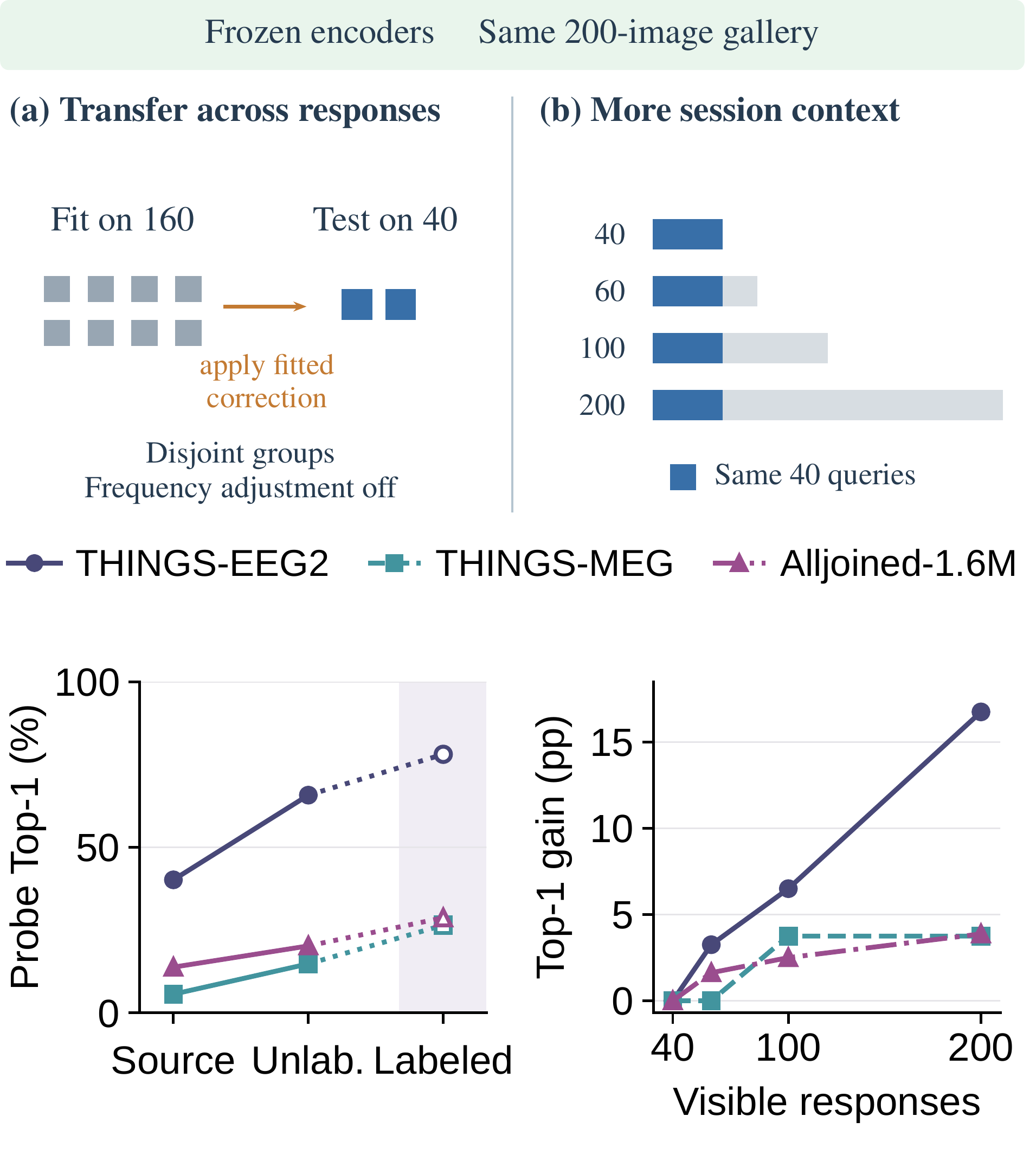}
\caption{\textbf{Correction transfer and session context.}
(a) Fit on $160$ responses and test on $40$ disjoint responses with $\beta=0$.
Open symbols: labeled-fit diagnostic.
(b) Decode the same $40$ queries as other responses join the fit.
Plot gains over $40$ responses. Encoders, query repetitions and the
$200$-image gallery stay fixed. Subject means ($10/4/20$);
(a) averages three splits per subject.}
\label{fig:readout_evidence}
\end{figure}

\subsection{Experimental setup}

We use three natural-image viewing datasets: THINGS-EEG2~\cite{Gifford_2022} ($10$ subjects, research-grade EEG), THINGS-MEG~\cite{Hebart_2023} ($4$ subjects, MEG), and Alljoined-1.6M~\cite{xu2025alljoined16mmilliontrialeegimagedataset} ($20$ subjects, consumer-grade EEG). These let us test the procedure with different recording instruments and signal quality.

Following the $200$-way leave-one-subject-out setting~\cite{ICLR2024_d0865cbe,NEURIPS2024_ba5f1233}, we exclude the test subject and test images when training the source encoders. For each new person, we use the unlabeled test session and fixed gallery to estimate the correction and image identities. We form three views from repeated presentations, as in \cref{sec:readout_view}. Aggregating the repetitions gives one response per candidate ($N=K=200$), but the pairings are unknown. The prior $\pi$ is uniform. We report Top-1 and Top-5 accuracy, averaged over subjects. This is a transductive evaluation: the unlabeled test responses are available together when we estimate the correction and assignments. Preprocessing details are in Supp.~\ref{app:implementation}~\cite{ICLR2024_d0865cbe,NEURIPS2024_ba5f1233,xu2025alljoined16mmilliontrialeegimagedataset}.

We compare with BraVL~\cite{Du_2023}, NICE~\cite{ICLR2024_d0865cbe}, ATM-S~\cite{NEURIPS2024_ba5f1233}, UBP~\cite{Wu_2025_CVPR}, AlignVis~\cite{pmlr-v267-rajabi25a}, BrainHiVE~\cite{ICLR2026_c5506f15}, MindAlign~\cite{chen2026mindalignbridgingeegvision}, and SATTC~\cite{Huang_2026_CVPR}. These results combine published numbers and our reproductions (Supp.~\ref{app:implementation}). We also compare against direct cosine retrieval with the same trained encoders and image embeddings, so we can measure what the decoding procedure itself adds (\cref{tab:structured_ablations}).

\subsection{Finding 1: Gains with fixed encoders}

We first ask how much we can gain without changing the trained encoders. Keeping both the encoders and image embeddings fixed, correction and joint inference raise EEG2 Top-1 from $41.1\%$ to $70.2\%$ (\cref{tab:structured_ablations}b). Both Top-1 and Top-5 improve on all three datasets. So most of the improvement is already possible before we update the encoders.

The complete procedure gives the highest Top-1 and Top-5 accuracy among the methods in \cref{tab:cszs_main}. Top-1 exceeds the strongest listed baseline by $53.8$, $12.5$, and $15.1$ percentage points on THINGS-EEG2, THINGS-MEG, and Alljoined-1.6M, respectively. But these methods also use different source models. To see how much the source model matters, we train the same CNN in the same way with two image representations (\cref{tab:structured_ablations}a). Replacing global CLIP features with spatial SigLIP~2 features raises EEG2 cosine Top-1 from $11.4\%$ to $33.8\%$. Adding CBraMod with its own pretraining and image representation gives $41.5\%$ with mean aggregation, or $41.1\%$ with our three response views (Supp.~\ref{app:source_bridge}).

We also check whether the gain needs two encoders or different response views. We use just one frozen CNN and repeat the full response aggregate in all three view positions, keeping the spatial image representation fixed. Correction and joint inference raise EEG2 Top-1 from $34.1\%$ with cosine retrieval to $59.3\%$. SATTC~\cite{Huang_2026_CVPR} gives $35.3\%$ with the same CNN, image representation and full-view observations. The gain also holds with global features and on the other datasets (Supp.~\ref{app:readout_controls}). Within the complete procedure, the affine fit helps EEG2 and MEG, although Alljoined-1.6M does slightly better without it (\cref{tab:structured_ablations}b). The initial shift and rescaling remain in place.

\subsection{Finding 2: The correction transfers}

If the correction captures something shared across a person's responses, it should also help on responses we did not use to fit it. We fit it on $160$ unlabeled responses and decode $40$ other responses from the same person against the same $200$-image gallery (\cref{fig:readout_evidence}a). The encoders stay fixed, and we turn off the frequency adjustment ($\beta=0$ in \eqref{eq:assignment}).

EEG2 Top-1 increases from $40.2\%$ to $65.8\%$, and both metrics improve on all three datasets. So the correction helps beyond the responses used to estimate it, within the same person and gallery.

We also ask how much the unknown image identities limit this fit. We repeat the experiment with the true identities for the $160$ fitting responses. Everything else stays the same: the encoders, image embeddings, map family, mean constraint and regularization. This adds $12.3$, $11.7$, and $8.5$ Top-1 percentage points across the three datasets (shaded reference in \cref{fig:readout_evidence}a). The same map family can do better when we know its targets, suggesting room to improve their estimation (Supp.~\ref{app:labeled_fit}).

\subsection{Finding 3: More responses help decoding}
\label{sec:session_size}

Now keep $40$ queries fixed and make more of the session available for estimation: we increase the collection from $40$ to $200$ responses (\cref{fig:readout_evidence}b). The same queries participate in every fit, and the encoders and gallery stay fixed. We use the larger collection to estimate both the correction and the assignments. For a partial collection, the uniform prior describes the expected image frequencies. We do not know its exact composition.

Query Top-1 increases by $16.8$, $3.8$, and $3.9$ percentage points on EEG2, MEG, and Alljoined-1.6M, respectively. We have added no recordings to an individual query. The gain comes from using other responses to help decode those same queries.

\begin{figure}[t]
\centering
\includegraphics[width=0.97\linewidth]{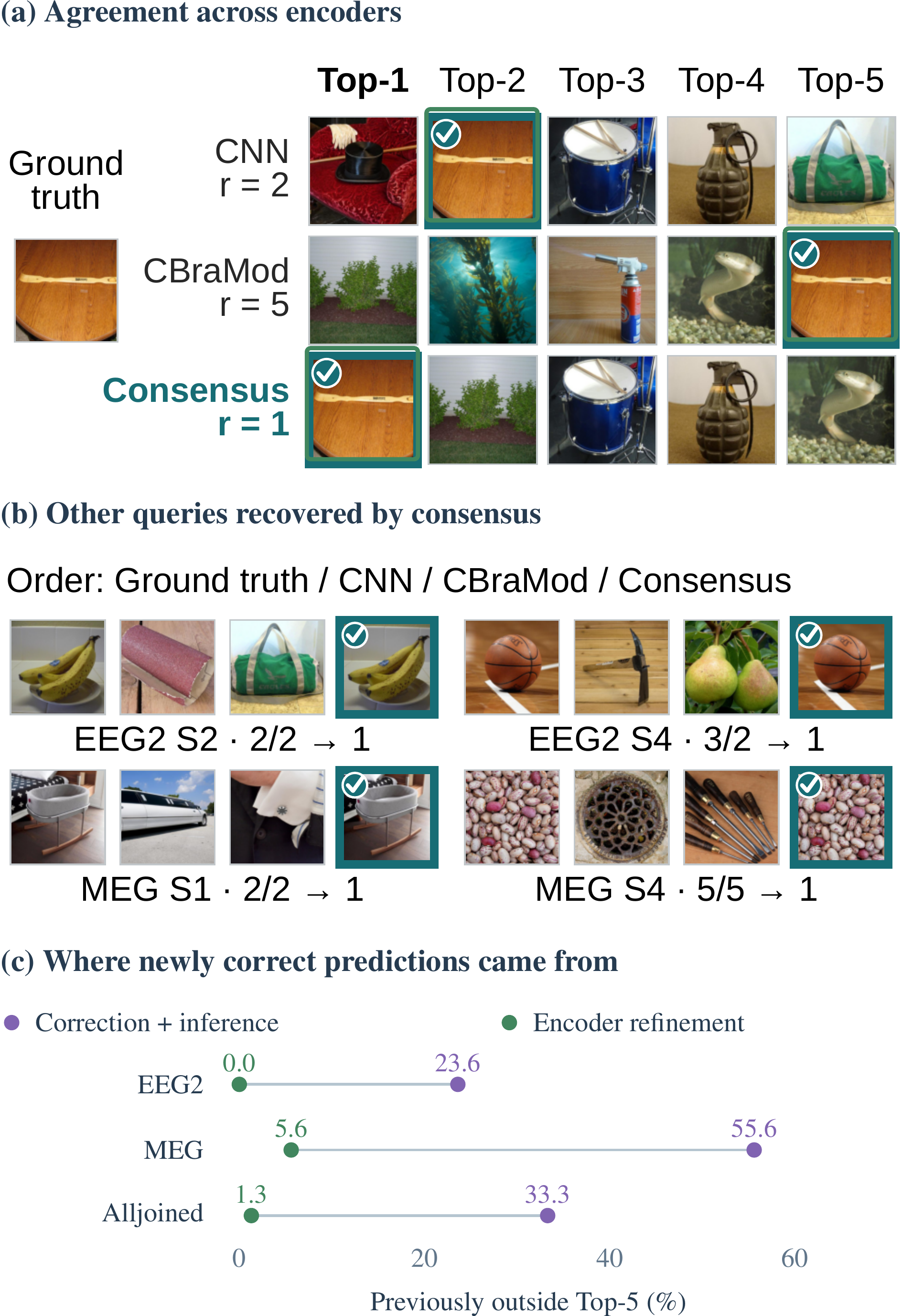}
\caption{\textbf{Combining encoders and refining predictions.}
(a) Alljoined-1.6M subject $2$: consensus retrieves the true image
from two wrong Top-1 predictions. (b) Four further queries and
ranks follow CNN / CBraMod $\rightarrow$ consensus among $200$ images.
(c) Among queries corrected at each stage, the percentage previously
outside the Top-5. Refinement mostly reorders nearby candidates.
All $10/4/20$ subjects and complete outcomes in Supp.~\ref{app:readout_analysis}
and \ref{app:interpretation}.}
\label{fig:readout_examples}
\end{figure}

\subsection{Finding 4: Collective decisions help retrieval}
\label{sec:ablation_studies}

We now look at the image decisions themselves. With the encoders fixed, we examine what changes when we combine their predictions and use the known image frequencies.

Combining the encoders' image weights with \eqref{eq:consensus} improves both metrics over either encoder alone on all three datasets (\cref{tab:structured_ablations}c). It correctly decodes $49$, $22$, and $127$ queries on EEG2, MEG, and Alljoined-1.6M for which both encoders' first choices were wrong. \Cref{fig:readout_examples}a shows how this can happen: the true image is the only candidate in both Top-5 lists and becomes the consensus Top-1 (complete counts in Supp.~\ref{app:readout_analysis}).

Next, we keep the corrected embeddings and similarity scores fixed and change only how we assign images to responses. Adding the occupancy penalty in \eqref{eq:assignment} raises frozen EEG2 Top-1 from $64.4\%$ to $70.2\%$. It improves Top-1 and increases the number of distinct images selected on all three datasets, consistent with \cref{fig:session_mechanism}b. Geometric averaging also gives higher accuracy than arithmetic averaging. Balanced transport improves EEG2 and Alljoined-1.6M further but lowers MEG Top-1. That alternative also averages encoder costs before inference, so the comparison changes more than how strictly we enforce the frequencies (Supp.~\ref{app:readout_controls}).

Finally, we use the inferred identities to update the encoders (\cref{sec:consolidation}). Both metrics improve on all three datasets. EEG2 Top-1 rises from $70.2\%$ to $73.8\%$ in $48$ updates. Among the queries these updates correct, only $0$--$5.6\%$ had their true image outside the Top-5 beforehand. For correction and inference with frozen encoders, that fraction was $23.6$--$55.6\%$ (\cref{fig:readout_examples}c). So the encoder updates mostly move an already highly ranked image into first place (all rank transitions and stage comparisons in Supp.~\ref{app:correction_depth} and \ref{app:consolidation_analysis}).

\begin{figure}[t]
\centering
\includegraphics[width=0.97\linewidth]{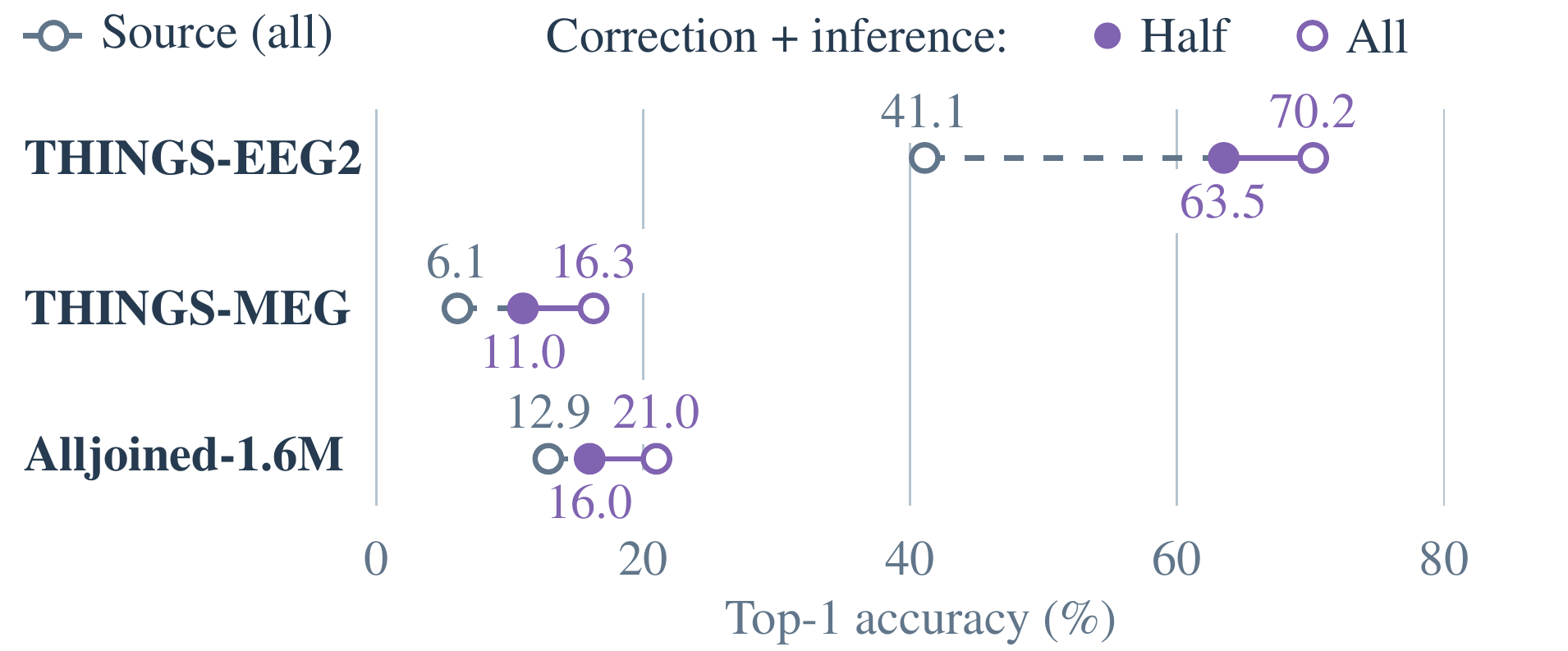}
\caption{\textbf{Session decoding with fewer repetitions.}
At approximately half the repetition budget, correction and inference
outperform full-budget source cosine retrieval on all three datasets.
Encoders, the $200$ response groups and gallery are fixed.
Points are subject means ($10/4/20$) and half-budget results average three
subset seeds. Exact budgets, full curves and Top-5 results: Supp.~\ref{app:repetition_budget}.}
\label{fig:repetition_summary}
\end{figure}
\paragraph{How many repetitions are needed?}
So far, we have used all available repetitions. We also check whether the gain persists with fewer repeats of each image, keeping the same $200$ response groups and gallery. At about half the repetitions, correction and inference reach $63.5\%$, $11.0\%$, and $16.0\%$ Top-1. These exceed source retrieval using all repetitions on each dataset (\cref{fig:repetition_summary}). More averaging still helps, but the gain does not require the full repetition budget. Here we reduce the recordings per image. \cref{sec:session_size} instead varies how many distinct responses are available. Full curves and Top-5 results are in Supp.~\ref{app:repetition_budget}.
\section{Related work}

\paragraph{Cross-subject transfer and the readout.}
Functional alignment in fMRI relates participant-specific coordinates to shared stimulus responses using temporally matched data~\cite{Haxby_2011,NIPS2015_b3967a0e}. Visual brain decoding also learns against visual or multimodal references~\cite{Du_2023,ICLR2024_d0865cbe,NEURIPS2024_ba5f1233}. Hierarchical targets, human-aligned encoders and uncertainty-aware image priors improve this alignment~\cite{ICLR2026_c5506f15,pmlr-v267-rajabi25a,Wu_2025_CVPR}. Target geometry and candidate structure further support label-free calibration and coordinate recovery~\cite{Huang_2026_CVPR,cui2026scoresubjectcoordinaterecovery}. These studies motivate separating transferable stimulus evidence from the subject-specific rule used to read it out.

\paragraph{Learning without paired data.}
Unsupervised adaptation has been studied with labeled source observations~\cite{NIPS2017_0070d23b} and with only a source-trained hypothesis~\cite{pmlr-v119-liang20a}. Point-set registration, including affine and nonrigid CPD~\cite{Myronenko_2010}, and unpaired embedding alignment~\cite{conneau2017word,pmlr-v89-grave19a} estimate transformations with unknown correspondences. We use this established construction to correct pretrained neural representations. Paired source training anchors the coordinates. Repeated-response views and protocol frequencies provide additional information for the new person. Distribution matching and identification of the intended mapping remain distinct, motivating additional identifying structure~\cite{pmlr-v267-shrestha25a}. Self-training also depends on provisional assignments that can reinforce errors through confirmation bias~\cite{Arazo_2020}. For neural retrieval, the question is what the collection can identify before pairing, and what information constrains the remaining unknowns.

\paragraph{Decoding with a known codebook.}
Blind equalization uses known signal properties to estimate a decoder without paired training symbols~\cite{johnson1998blind}. Joint channel and symbol estimation~\cite{kaleh1994joint} and variational blind receivers~\cite{lauinger2022blindequalizationchannelestimation} treat the measurement rule and latent identities as coupled unknowns constrained by a known alphabet. For neural retrieval, the known gallery similarly provides possible targets for an unlabeled session. We use this strategy to order correction fitting and image inference, with a restricted map shared across responses. The frozen-encoder, disjoint-transfer and collection-size comparisons test the value of this construction in the neural decoding setting.
\section{Conclusion}
In this work, we developed a procedure for decoding a new person's recordings using their unlabeled session and a fixed image gallery. We fit one correction across the responses and use the known image frequencies to decode them jointly. Experiments on research-grade EEG, MEG and consumer-grade EEG show substantial gains with the trained encoders fixed. A short encoder update improves accuracy further. We also show that the correction transfers to other responses from the same person, and that using more of the session improves decoding of the same queries.
\section*{LLM Usage Statement}
The authors wrote the first draft of the paper without AI/LLM help. LLM tools were used to revise and shorten author-written text, including sentence-level adjustments as well as grammatical checks.
These models were also used for \LaTeX~ formatting and citation verification. All figures were prepared with assistance from Codex and Gemini in writing TikZ code. Codex was also used for experimental planning and coding assistance. All AI-assisted content was reviewed and verified by the authors.

\clearpage

\appendix
\twocolumn[{\centering\Large\textbf{\papertitle}\\[.5em]Supplementary Material\\[1em]}]

\noindent Section numbers follow the main paper.
See \ref{app:implementation} for experimental settings (p.~\pageref{app:implementation}),
\ref{app:readout_controls} for frozen encoder comparisons (pp.~\pageref{app:readout_controls}--\pageref{fig:repetition_budget}),
and \ref{app:interpretation} for rank changes and transfer (p.~\pageref{app:interpretation}).

\section{Collective assignment}
\setcounter{subsection}{5}
\subsection{Uniqueness and the collective assignment rule}
\label{app:fixed_point}

For fixed finite costs, positive $\pi$ and $\varepsilon>0$, the row entropy term in \eqref{eq:assignment} is strictly convex. The occupancy penalty is convex for $\beta\ge0$ because $\bar q$ is linear in $Q$. The feasible set $\mathcal U$ is compact, so the continuous objective has a unique minimizer.

The minimizer is positive. If an entry is zero, moving a small mass $t$ to it from a positive entry in the same row gives the row entropy an increment proportional to $t\log t$. The cost changes by $O(t)$, and the occupancy term has a finite or negative infinite directional derivative. The total objective therefore decreases for small positive $t$.

At the minimizer, the row constraints give
\[
E_{ij}+\varepsilon\log(Q_{ij}/\pi_j)
+\beta\log(\bar q_j/\pi_j)=c_i,
\]
where $c_i$ is constant within each row. Exponentiating and normalizing gives \eqref{eq:offsets}. Conversely, a positive matrix satisfying these row equations is stationary on the row constraints and minimizes the convex objective.

\section{Fitting the correction}

\subsection{Matching location and scale}
\label{app:geometry}

Consider one view before unit normalization. Let $Z$ be its response embedding and $G$ its reference embedding under a distribution of correspondences. For each coordinate $k$,
\begin{align*}
\tfrac12\mathbb E(Z_k-G_k)^2
={}&\tfrac12(\mu_{Z,k}-\mu_{G,k})^2
+\tfrac12(\sigma_{Z,k}-\sigma_{G,k})^2\\
&+\sigma_{Z,k}\sigma_{G,k}-\mathrm{Cov}(Z_k,G_k).
\end{align*}
The last two terms on the second line together are nonnegative by the Cauchy--Schwarz inequality. The response moments come from the collection. When the reference marginal is $\pi$, its moments come from the gallery weighted by $\pi$. Matching these moments removes the first two squared terms without resolving the correspondence. The shared map then uses soft targets to fit the corrected representations.

\subsection{The shared map}
\label{app:affine}

For a row of weights $q$ and its target $t=\sum_jq_jg_j$, expanding the square gives
\[
\tfrac12\sum_j q_j\|z-g_j\|^2
=\tfrac12\|z-t\|^2+\tfrac12\sum_j q_j\|g_j-t\|^2.
\]
The second term is constant during the fit. With the mean constraint $b=\mu_G-\mu_XA$, the stacked residual is $X^c A-\tilde QG^c$, giving \eqref{eq:affine}.

Writing the regularizer in \eqref{eq:correction_penalty} in matrix form gives
\[
\Omega(A)=\tfrac{\lambda}{2}
\big(\|A-I\|_F^2+\|A\|_F^2-d\big)-\lambda\log|\det A|.
\]
Let $T=\tilde QG^c$ and set
\[
H=\frac{(X^c)^\top X^c}{VN}+2\lambda I,\qquad
C=\frac{(X^c)^\top T}{VN}+\lambda I .
\]
If $H^{-1/2}C=U\operatorname{diag}(s)W^\top$, a global minimizer is
\[
A^\ast=H^{-1/2}U\operatorname{diag}(r)W^\top,\qquad
r_k=\frac{s_k+\sqrt{s_k^2+4\lambda}}{2}.
\]

To see this, set $B=H^{1/2}A$ and $M=H^{-1/2}C$. Up to a constant, the objective becomes
\[
\tfrac12\|B\|_F^2-\operatorname{tr}(M^\top B)-\lambda\log|\det B|.
\]
For fixed singular values $u_k$ of $B$, the trace is largest when the singular vectors align with those of $M$ in decreasing order. Each resulting term $\tfrac12u_k^2-s_ku_k-\lambda\log u_k$ is minimized at $r_k>0$. The roots preserve the order of the $s_k$, so the displayed solution attains the bound. This uses the transform update of Ravishankar and Bresler~\cite{Ravishankar_2013} with the identity anchor included in $H$ and $C$.

\section{Candidate offsets and consensus}

\subsection{Solving for the candidate offsets}
\label{app:infomax}

For $\beta>0$, let $\kappa=\beta/\varepsilon$, $L_{ij}=\log\pi_j-E_{ij}/\varepsilon$ and $t_j(\gamma)=\pi_j e^{\gamma_j/\kappa}$. Let $Q(\gamma)$ be the row normalization of $e^{L_{ij}-\gamma_j}$ and let $\bar q(\gamma)$ be its occupancy. The offset solver minimizes
\[
d(\gamma)=\frac1N\sum_i\log\sum_j e^{L_{ij}-\gamma_j}
+\kappa\sum_j\big(t_j(\gamma)-\pi_j\big).
\]
The first term is convex and the exponential term is strictly convex. The gradient of $d$ is $t-\bar q$, and its Hessian is
\[
\nabla^2d=\operatorname{diag}(\bar q+t/\kappa)
-\tfrac1N Q(\gamma)^\top Q(\gamma).
\]
At the solution of \eqref{eq:assignment}, the offsets in \eqref{eq:offsets} satisfy $t=\bar q$. They therefore give the unique minimizer of $d$.

Let $F$ be the objective in \eqref{eq:assignment}. Minimizing the row terms with costs $E_{ij}/\varepsilon+\gamma_j$ gives the negative log normalizers. Minimizing $\kappa\KL(r\,\|\,\pi)-\gamma^\top r$ for $r\ge0$, with the KL expression extended by $-\sum_j r_j+\sum_j\pi_j$, gives $\kappa\sum_j(\pi_j-t_j)$. Taking $r=\bar q$ gives $F(Q)+\varepsilon d(\gamma)\ge0$, with equality when $Q=Q(\gamma)$ and $\bar q=t$.

We start at $\gamma=0$ and use Newton steps with backtracking. The dual gradient and duality gap monitor convergence. When $\beta=0$, the offsets are zero and each row is normalized directly.

\setcounter{subsection}{2}
\subsection{Combining assignments across encoders}
\label{app:consensus_proof}

For encoder $m$, \eqref{eq:offsets} gives $\hat Q_{m,ij}\propto\pi_j e^{-E_{m,ij}/\varepsilon-\gamma^{(m)}_j}$. Multiplying these expressions with weights $\omega_m$ and normalizing over candidates gives
\[
Q^\star_{ij}\propto\pi_j
\exp\!\left(-\frac{\sum_m\omega_m E_{m,ij}}{\varepsilon}
-\sum_m\omega_m\gamma^{(m)}_j\right).
\]
The weights sum to one, so the prior appears once. Solving with the mean cost uses the same mean evidence and offsets obtained from the occupancy of that single solution. The two procedures coincide at $\beta=0$. With the occupancy penalty active, they generally produce different offsets.

\setcounter{section}{5}
\section{Experimental settings}
\label{app:implementation}

\paragraph{Preprocessing and response views.}
THINGS-EEG2 and Alljoined-1.6M use $63$ and $32$ EEG channels at $250$\,Hz, respectively. Following NICE and the Alljoined release, we estimate multivariate noise normalization from each participant's training partition, including that of the held-out participant~\cite{ICLR2024_d0865cbe,xu2025alljoined16mmilliontrialeegimagedataset}. THINGS-MEG uses $271$ channels at $200$\,Hz following ATM~\cite{NEURIPS2024_ba5f1233}. At test time, we aggregate preprocessed repetitions of the same stimulus with the smoothed geometric median. We use these unlabeled response groups and the fixed gallery to fit the readout. The full view uses every repetition and the two half views use disjoint subsets. The split is $40+40$ for THINGS-EEG2, $6+6$ for THINGS-MEG, and two nearly equal halves for Alljoined-1.6M.

\paragraph{Sources for the comparison.}
In \cref{tab:cszs_main}, the THINGS-EEG2 results for UBP, BrainHiVE, MindAlign and SATTC come from the respective papers~\cite{Wu_2025_CVPR,ICLR2026_c5506f15,chen2026mindalignbridgingeegvision,Huang_2026_CVPR}. The THINGS-EEG2 entry in the ATM-S row is reported in BrainHiVE~\cite{ICLR2026_c5506f15}. The THINGS-MEG results for BrainHiVE and MindAlign come from their respective papers~\cite{ICLR2026_c5506f15,chen2026mindalignbridgingeegvision}.

We rerun the remaining baselines on the same preprocessed recordings, image partitions and $200$-way leave-one-subject-out folds as our method. Each baseline keeps its own model and visual reference. We follow the cross-subject evaluation of NICE and ATM~\cite{ICLR2024_d0865cbe,NEURIPS2024_ba5f1233}, using NICE preprocessing for THINGS-EEG2 and ATM preprocessing for THINGS-MEG. For Alljoined-1.6M we use the data partitions and preprocessing of the official release~\cite{xu2025alljoined16mmilliontrialeegimagedataset}.

\paragraph{Source encoders and references.}
The CNN builds on NICE and uses spatial SigLIP~2 features~\cite{ICLR2024_d0865cbe,tschannen2025siglip2multilingualvisionlanguage}. The second encoder is pretrained CBraMod~\cite{ICLR2025_bbbd6d91}. Its visual reference combines SynCLR, C-RADIO and latent diffusion features following the fusion approach of BrainHiVE~\cite{Tian_2024_CVPR,Ranzinger_2024_CVPR,Rombach_2022_CVPR,ICLR2026_c5506f15}. Following MindAlign~\cite{chen2026mindalignbridgingeegvision}, we train the CNN with bidirectional contrastive losses for EEG--image and image--text pairs, weighted by $0.9$ and $0.1$, respectively. Source validation selects the training duration before refitting on the source subjects.

\paragraph{Correction and joint inference.}
We match the view moments to the image embeddings before unit normalization. The mean $\mu_G$ of the unit-normalized gallery then sets the affine translation and centers the scores. We initialize proposals with $A=I$ and $b=\mu_G-\mu_X$. At temperature $\tau_{\mathrm{cal}}=0.035$, the proposal cost is
\[
E^0_{v,ij}=\tfrac12\|h_{vi}+b-g_j\|^2+\tfrac12 r^0_j,
\]
where $r^0_j$ is the mean of the ten largest cosine similarities between $g_j$ and the full-view encodings $h_{0i}$ before translation. We fit the shared map with $\lambda$ set to the total variance of the matched full view divided by the collection size $N$, with a variance floor of $10^{-12}$.

For each encoder and view, we center the calibrated response and gallery embeddings by $\mu_G$, normalize them to unit length and compute the cosine similarities $C_{v,ij}$. The candidate density $r_{v,j}$ is the mean similarity of image $j$ to its ten nearest responses~\cite{conneau2017word}. The cost is $E_{ij}=-\bar C_{ij}+\tfrac12\bar r_j$, where the bars average over views. We use $\varepsilon=0.0175$ and $\beta=0.0525$ in \eqref{eq:assignment}.

\paragraph{Encoder updates.}
We update the CNN, CBraMod and CNN in three successive blocks of $16$ steps. We use AdamW~\cite{loshchilov2019decoupled} with a learning rate of $2\times10^{-5}$ and set the student temperature to $\tau_s=0.07$. Each block fixes the consensus computed at its start. The loss uses the initial correction throughout, while the refreshed correction supplies the subsequent consensus estimates and the final rankings.

\subsection{Source initialization comparisons}
\label{app:source_bridge}

The first two rows of \cref{tab:structured_ablations}a compare global CLIP-L/14 and spatial SigLIP~2 with the same CNN, training recipe, source data and evaluation folds~\cite{pmlr-v139-radford21a,tschannen2025siglip2multilingualvisionlanguage}. Both use mean aggregation and cosine retrieval. The third row adds CBraMod with its own training and visual reference. Panels (b) and (c) use the same two source encoders and references with the three robust response views.
\begin{table*}[!t]
\caption{Complete consensus outcomes. Each cell $abc$ counts queries for which CNN, CBraMod, and consensus are correct ($1$) or incorrect ($0$), respectively. Each row includes $200$ queries per held-out subject.}
\label{tab:identity_outcomes}
\centering
\begin{tabular}{@{}llrrrrrrrr@{}}
\toprule
Dataset & Stage & 000 & 001 & 010 & 011 & 100 & 101 & 110 & 111 \\
\midrule
THINGS-EEG2 & Frozen & 420 & 49 & 92 & 245 & 84 & 222 & 0 & 888 \\
THINGS-EEG2 & Final & 366 & 22 & 66 & 169 & 92 & 106 & 0 & 1179 \\
THINGS-MEG & Frozen & 623 & 22 & 20 & 35 & 27 & 33 & 0 & 40 \\
THINGS-MEG & Final & 621 & 12 & 14 & 34 & 22 & 34 & 0 & 63 \\
Alljoined-1.6M & Frozen & 2774 & 127 & 233 & 269 & 154 & 181 & 0 & 262 \\
Alljoined-1.6M & Final & 2775 & 98 & 198 & 276 & 138 & 164 & 0 & 351 \\
\bottomrule
\end{tabular}
\end{table*}
\begin{table*}[!t]
\caption{Readout comparisons with a fixed CNN and visual reference within each panel. All encoders remain frozen. Cosine and SATTC use the robust full view. Our identified readout uses either three copies of that full view or the original full and half views. Top-1 and Top-5 accuracy (\%) are subject means over all $10/4/20$ folds.}
\label{tab:fixed_source_readouts}
\centering
\begin{tabular}{@{}lrrrrrr@{}}
\toprule
& \multicolumn{2}{c}{\textbf{THINGS-EEG2}} & \multicolumn{2}{c}{\textbf{THINGS-MEG}} & \multicolumn{2}{c}{\textbf{Alljoined-1.6M}} \\
\cmidrule(lr){2-3}\cmidrule(lr){4-5}\cmidrule(lr){6-7}
Setting & Top-1 & Top-5 & Top-1 & Top-5 & Top-1 & Top-5 \\
\midrule
\multicolumn{7}{@{}l}{\textit{(a) Global reference}} \\
Source cosine & 11.5 & 34.6 & 2.3 & 8.6 & 3.8 & 14.8 \\
SATTC calibration~\cite{Huang_2026_CVPR} & 11.9 & 30.1 & 2.0 & 9.1 & 4.0 & 13.1 \\
Identified, repeated full & 17.5 & 44.8 & 3.6 & 13.6 & 4.8 & 16.7 \\
Identified, three views & 17.8 & 44.9 & 3.6 & 13.8 & 5.0 & 17.2 \\
\midrule
\multicolumn{7}{@{}l}{\textit{(b) Spatial reference}} \\
Source cosine & 34.1 & 66.0 & 5.4 & 18.9 & 8.8 & 27.7 \\
SATTC calibration~\cite{Huang_2026_CVPR} & 35.3 & 64.6 & 4.8 & 14.9 & 6.8 & 21.4 \\
Identified, repeated full & 59.3 & 87.3 & 11.5 & 28.4 & 14.6 & 36.6 \\
Identified, three views & 59.7 & 87.0 & 12.5 & 31.3 & 14.9 & 37.5 \\
\bottomrule
\end{tabular}
\end{table*}
\newpage
\section{Consensus outcomes}
\label{app:readout_analysis}

\Cref{tab:identity_outcomes} reports all correctness combinations for the two branches and their consensus. Among the $49$, $22$ and $127$ queries recovered by frozen consensus after two wrong first choices, the true image appeared in both branches' Top-5 lists for $45$, $15$ and $95$ queries, respectively. Every recovered query had the true image in at least one branch's Top-5.

In \cref{fig:readout_examples}a,b, both frozen encoders rank the true image in their Top-5 but miss it at Top-1. Their consensus ranks it first. We order these cases by image and then subject. Panel (a) shows the first Alljoined-1.6M case with distinct Top-5 lists. Panel (b) shows the first two distinct stimuli from each of EEG2 and MEG.
\newpage
\section{Frozen encoder comparisons}
\label{app:readout_controls}

\paragraph{Comparison at fixed source representations.}
Within each visual reference scheme, \cref{tab:fixed_source_readouts} fixes the CNN checkpoint, image reference and response groups. Cosine retrieval and SATTC use the robust full view~\cite{Huang_2026_CVPR}. The repeated full view condition uses three copies of that aggregate. The three view condition uses the full view and the two disjoint halves. Correction and joint inference improve retrieval with both references across the three datasets.

\paragraph{Assignment at fixed geometry.}
\Cref{tab:correspondence_controls} keeps the calibrated representations and costs fixed. The no mass condition sets $\beta=0$. The pooling comparison combines the same encoder assignments by geometric or arithmetic averaging. Balanced transport averages costs across encoders before enforcing both marginals with the same entropy coefficient~\cite{NIPS2013_af21d0c9}. The table reports accuracy and coverage of the gallery by Top-1 predictions.

\twocolumn[{  \begin{minipage}{\textwidth}
\captionof{table}{Assignment at fixed calibrated geometry. Accuracy, coverage (Cov.) and maximum occupancy (Max.) are percentages. Coverage is the share of candidates receiving a Top-1 prediction. Maximum occupancy is the largest share of Top-1 predictions received by one candidate. All $10/4/20$ folds are included.}
\label{tab:correspondence_controls}
\centering
\small
\setlength{\tabcolsep}{3.2pt}
\begin{tabular}{@{}lrrrrrrrrrrrr@{}}
\toprule
& \multicolumn{4}{c}{\textbf{THINGS-EEG2}} & \multicolumn{4}{c}{\textbf{THINGS-MEG}} & \multicolumn{4}{c}{\textbf{Alljoined-1.6M}} \\
\cmidrule(lr){2-5}\cmidrule(lr){6-9}\cmidrule(lr){10-13}
Setting & Top-1 & Top-5 & Cov. & Max. & Top-1 & Top-5 & Cov. & Max. & Top-1 & Top-5 & Cov. & Max. \\
\midrule
No mass correction & 64.4 & 90.2 & 74.6 & 1.8 & 15.8 & 37.0 & 64.9 & 2.5 & 19.3 & 46.9 & 59.1 & 2.8 \\
Geometric (main) & 70.2 & 92.0 & 81.9 & 1.5 & 16.3 & 37.4 & 71.8 & 1.8 & 21.0 & 47.6 & 68.5 & 1.9 \\
Arithmetic pooling & 67.5 & 91.5 & 81.0 & 1.6 & 14.4 & 33.4 & 74.3 & 1.5 & 20.2 & 46.0 & 70.7 & 1.9 \\
Balanced transport & 75.9 & 95.0 & 95.3 & 1.0 & 15.4 & 37.4 & 86.5 & 1.1 & 21.8 & 48.1 & 83.6 & 1.2 \\
\bottomrule
\end{tabular}
\end{minipage}\par\bigskip
  \begin{minipage}{\textwidth}\centering
    \includegraphics[width=\textwidth]{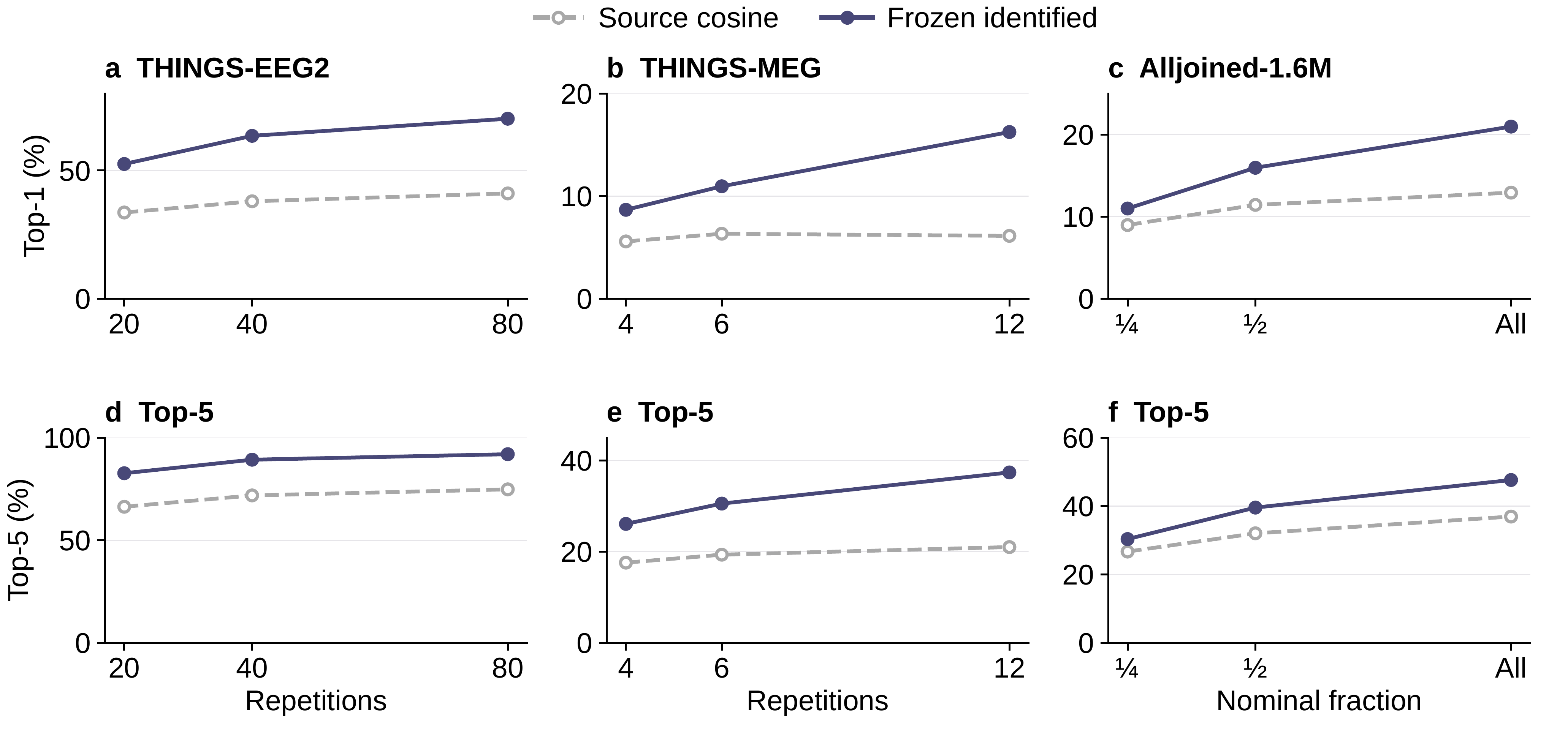}
    \captionof{figure}{Retrieval across repetition budgets with frozen encoders. Top-1 is shown above Top-5. Each point averages the held-out subjects. Source cosine and correction with joint inference use the same observations at each budget.}
    \label{fig:repetition_budget}
  \end{minipage}
  \par\medskip
}]
\paragraph{More responses with the occupancy penalty off.}
As in \cref{fig:readout_evidence}b, the same $40$ queries are included in both the smaller and larger collections. At each size, the two conditions share the correction, candidate densities and $\varepsilon$. With the occupancy penalty off, increasing the collection from $40$ to $200$ responses still improves both metrics on all three datasets (\cref{tab:context_occupancy}).

\par\medskip\noindent\begin{minipage}{\columnwidth}
\captionof{table}{Top-1 and Top-5 accuracy (\%) on the same $40$ queries with frozen encoders and a fixed gallery of $200$ images. $N$ counts all visible responses, including the queries. Entries are means over held-out subjects.}
\label{tab:context_occupancy}
\centering
\small
\setlength{\tabcolsep}{3pt}
\begin{tabular}{@{}ccccc@{}}
\toprule
$\beta$ & $N$ & \shortstack{\textbf{THINGS-}\\\textbf{EEG2}}
& \shortstack{\textbf{THINGS-}\\\textbf{MEG}}
& \shortstack{\textbf{Alljoined-}\\\textbf{1.6M}} \\
\midrule
$0.0525$ & $40$  & 57.0 / 83.8 & 20.0 / 40.6 & 18.4 / 44.3 \\
$0.0525$ & $200$ & 73.8 / 94.3 & 23.8 / 44.4 & 22.3 / 48.3 \\
\midrule
$0$ & $40$  & 57.8 / 85.0 & 18.1 / 38.8 & 17.6 / 44.1 \\
$0$ & $200$ & 65.0 / 92.3 & 23.8 / 43.8 & 21.3 / 47.4 \\
\bottomrule
\end{tabular}
\end{minipage}\par\medskip

\paragraph{Repetition budget.}
\label{app:repetition_budget}
\Cref{fig:repetition_budget} gives Top-1 and Top-5 for the settings in \cref{fig:repetition_summary}. EEG2 uses $20$, $40$ and $80$ repetitions. MEG uses $4$, $6$ and $12$. Alljoined-1.6M has $77$ to $84$ repetitions per image, and its quarter and half budgets retain $20$ to $21$ and $39$ to $42$. For each subject, we average over three random draws. Within each draw, the repetitions at each smaller budget form a subset of those at the next larger budget. We rebuild the views for each budget and keep the gallery, encoders and estimation settings fixed.
\newlength{\appendixcolumnwidth}
\setlength{\appendixcolumnwidth}{\columnwidth}
\onecolumn
\noindent\begin{minipage}[t]{\appendixcolumnwidth}
\vspace{0pt}\section{Retrieval across the update blocks}
\label{app:consolidation_analysis}

\Cref{tab:consolidation_stages} follows the same trajectory from the frozen readout through the three blocks of encoder updates. At each boundary we estimate the readout again and rank the images against the same gallery. The last block gives the final retrieval scores in \cref{tab:cszs_main}.
\end{minipage}\hfill
\begin{minipage}[t]{\appendixcolumnwidth}
\vspace{0pt}\par\medskip\noindent\begin{minipage}{\columnwidth}
\captionof{table}{Retrieval after each update block. Entries give mean Top-1 and Top-5 accuracy (\%) across all held-out subjects.}
\label{tab:consolidation_stages}
\centering
\small
\setlength{\tabcolsep}{2.5pt}
\begin{tabular}{@{}lccc@{}}
\toprule
Setting & \shortstack{\textbf{THINGS-}\\\textbf{EEG2}}
& \shortstack{\textbf{THINGS-}\\\textbf{MEG}}
& \shortstack{\textbf{Alljoined-}\\\textbf{1.6M}} \\
\midrule
Frozen (0) & 70.2 / 92.0 & 16.3 / 37.4 & 21.0 / 47.6 \\
CNN (16) & 71.7 / 93.2 & 17.1 / 38.5 & 21.7 / 48.4 \\
CBraMod (32) & 73.2 / 94.7 & 16.8 / 39.1 & 22.2 / 48.6 \\
CNN (48) & 73.8 / 95.4 & 17.9 / 40.1 & 22.2 / 49.3 \\
\bottomrule
\end{tabular}
\end{minipage}\par\medskip
\end{minipage}\par\medskip
\section{Changes in true image rank}
\label{app:interpretation}

\noindent\begin{minipage}{\textwidth}
  \captionof{table}{Complete transitions of true-image ranks across all $6800$ queries. Within each phase, rows give the previous rank bin and columns give the next rank bin. The first panel starts at source cosine. The second starts at the frozen readout. Every query appears once in each phase.}
\label{tab:complete_rank_flow}
\centering
\small
\setlength{\tabcolsep}{8pt}
\begin{tabular}{@{}llrrrrrrrr@{}}
\toprule
& & \multicolumn{4}{c}{Identification: next (frozen) rank} & \multicolumn{4}{c}{Consolidation: next (final) rank} \\
\cmidrule(lr){3-6}\cmidrule(l){7-10}
Task & Previous rank & 1 & 2--5 & 6--20 & 21--200 & 1 & 2--5 & 6--20 & 21--200 \\
\midrule
THINGS-EEG2 & 1 & 785 & 35 & 1 & 0 & 1393 & 11 & 0 & 0 \\
 & 2--5 & 473 & 184 & 16 & 2 & 83 & 350 & 2 & 0 \\
 & 6--20 & 126 & 175 & 73 & 2 & 0 & 71 & 71 & 0 \\
 & 21--200 & 20 & 41 & 52 & 15 & 0 & 0 & 10 & 9 \\
\midrule
THINGS-MEG & 1 & 31 & 13 & 2 & 3 & 125 & 5 & 0 & 0 \\
 & 2--5 & 44 & 45 & 23 & 7 & 17 & 136 & 16 & 0 \\
 & 6--20 & 43 & 58 & 64 & 34 & 1 & 37 & 172 & 11 \\
 & 21--200 & 12 & 53 & 132 & 236 & 0 & 0 & 30 & 250 \\
\midrule
Alljoined-1.6M & 1 & 349 & 131 & 36 & 1 & 809 & 30 & 0 & 0 \\
 & 2--5 & 327 & 434 & 183 & 16 & 79 & 941 & 46 & 0 \\
 & 6--20 & 129 & 371 & 512 & 154 & 1 & 110 & 954 & 45 \\
 & 21--200 & 34 & 130 & 379 & 814 & 0 & 0 & 72 & 913 \\
\bottomrule
\end{tabular}
\end{minipage}\par\bigskip
\noindent\begin{minipage}[t]{\appendixcolumnwidth}
\vspace{0pt}
\paragraph{Rank transitions.}
\label{app:correction_depth}
\Cref{tab:complete_rank_flow} tracks the true image rank for every query across both transitions in \cref{fig:readout_examples}c. A query is corrected when its rank moves from below first place to first place. For these queries, the figure adds the counts in the two previous rank bins outside the Top-5 and divides by the total corrected count for that stage. The table also shows how often a previously correct prediction changes.

\paragraph{Fitting with known image identities.}
\label{app:labeled_fit}
For each subject we fit to $160$ responses and test on $40$ disjoint responses against the same $200$ images. The moment statistics, affine map and response-dependent candidate densities use the fit responses. We hold these estimates fixed when evaluating the other responses. To measure the effect of knowing the fit identities, we replace the soft targets in the same map fit with the true image embeddings. The encoders, references, mean constraint and regularization stay fixed, and both fits use $\beta=0$. \Cref{tab:calibration_transfer} gives the scores averaged over three splits per subject.
\end{minipage}\hfill
\begin{minipage}[t]{\appendixcolumnwidth}
\vspace{0pt}
\par\medskip\noindent\begin{minipage}{\columnwidth}
\captionof{table}{Retrieval on $40$ disjoint responses after fitting on $160$ responses. Both fits use $\beta=0$ and a fixed $200$ image gallery. The labeled fit uses known identities for the fit responses. Each cell gives Top-1 and Top-5 accuracy (\%), averaged over three splits per subject and then over subjects.}
\label{tab:calibration_transfer}
\centering
\small
\setlength{\tabcolsep}{3pt}
\begin{tabular}{@{}lccc@{}}
\toprule
Setting & \shortstack{\textbf{THINGS-}\\\textbf{EEG2}} & \shortstack{\textbf{THINGS-}\\\textbf{MEG}} & \shortstack{\textbf{Alljoined-}\\\textbf{1.6M}} \\
\midrule
Source cosine & 40.2 / 73.5 & 5.6 / 20.6 & 13.8 / 36.8 \\
Unlabeled fit & 65.8 / 90.8 & 14.8 / 36.5 & 20.2 / 47.4 \\
\midrule
Labeled fit & 78.1 / 96.1 & 26.5 / 57.9 & 28.7 / 60.3 \\
\bottomrule
\end{tabular}
\end{minipage}\par\medskip
\end{minipage}\par


\clearpage
{
    \small
    \begin{thebibliography}{47}
\bibitem{Arazo_2020}
Eric Arazo, Diego Ortego, Paul Albert, Noel~E. O’Connor, and Kevin
  McGuinness.
\newblock Pseudo-labeling and confirmation bias in deep semi-supervised
  learning.
\newblock In \emph{2020 International Joint Conference on Neural Networks
  (IJCNN)}, page 1–8, 2020.

\bibitem{NIPS2015_b3967a0e}
Po-Hsuan Chen, Janice Chen, Yaara Yeshurun, Uri Hasson, James Haxby, and
  Peter~J. Ramadge.
\newblock {A Reduced-Dimension fMRI Shared Response Model}.
\newblock In \emph{Neural Information Processing Systems}, pages 460--468,
  2015.

\bibitem{chen2026mindalignbridgingeegvision}
Zexuan Chen, Sichao Liu, Runhao Lu, Huichao Qi, Alexandra Woolgar, Xi~Vincent
  Wang, and Lihui Wang.
\newblock Mindalign: Bridging eeg, vision, and language for zero-shot visual
  decoding, 2026.

\bibitem{Chizat_2018}
Lénaïc Chizat, Gabriel Peyré, Bernhard Schmitzer, and François-Xavier
  Vialard.
\newblock Scaling algorithms for unbalanced optimal transport problems.
\newblock \emph{Mathematics of Computation}, 87\penalty0 (314):\penalty0
  2563–2609, 2018.

\bibitem{NIPS2017_0070d23b}
Nicolas Courty, Rémi Flamary, Amaury Habrard, and Alain Rakotomamonjy.
\newblock {Joint Distribution Optimal Transportation for Domain Adaptation}.
\newblock In \emph{Neural Information Processing Systems}, pages 3730--3739,
  2017.

\bibitem{cui2026scoresubjectcoordinaterecovery}
Zhenyao Cui, Siyuan Kan, Siyang Li, Ziwei Wang, and Dongrui Wu.
\newblock Score: Subject coordinate recovery for label-free cross-subject
  eeg-to-image retrieval, 2026.

\bibitem{NIPS2013_af21d0c9}
Marco Cuturi.
\newblock {Sinkhorn Distances: Lightspeed Computation of Optimal Transport}.
\newblock In \emph{Neural Information Processing Systems}, pages 2292--2300,
  2013.

\bibitem{Dohle_2025}
Esmee Dohle, Eleanor Swanson, Luka Jovanovic, Suraya Yusuf, Lucy Thompson,
  Hugo~Layard Horsfall, William Muirhead, Luke Bashford, and Jamie Brannigan.
\newblock Toward the clinical translation of implantable brain–computer
  interfaces for motor impairment: Research trends and outcome measures.
\newblock \emph{Advanced Science}, 12\penalty0 (32), 2025.

\bibitem{Du_2023}
Changde Du, Kaicheng Fu, Jinpeng Li, and Huiguang He.
\newblock Decoding visual neural representations by multimodal learning of
  brain-visual-linguistic features.
\newblock \emph{IEEE Transactions on Pattern Analysis and Machine
  Intelligence}, 45\penalty0 (9):\penalty0 10760–10777, 2023.

\bibitem{D_fossez_2023}
Alexandre Défossez, Charlotte Caucheteux, Jérémy Rapin, Ori Kabeli, and
  Jean-Rémi King.
\newblock Decoding speech perception from non-invasive brain recordings.
\newblock \emph{Nature Machine Intelligence}, 5\penalty0 (10):\penalty0
  1097–1107, 2023.

\bibitem{Gifford_2022}
Alessandro~T. Gifford, Kshitij Dwivedi, Gemma Roig, and Radoslaw~M. Cichy.
\newblock A large and rich eeg dataset for modeling human visual object
  recognition.
\newblock \emph{NeuroImage}, 264:\penalty0 119754, 2022.

\bibitem{pmlr-v89-grave19a}
Edouard Grave, Armand Joulin, and Quentin Berthet.
\newblock Unsupervised alignment of embeddings with wasserstein procrustes.
\newblock In \emph{Proceedings of the Twenty-Second International Conference on
  Artificial Intelligence and Statistics}, pages 1880--1890, 2019.

\bibitem{Haxby_2011}
James V. Haxby, J. Swaroop Guntupalli, Andrew C. Connolly, Yaroslav O.
  Halchenko, Bryan R. Conroy, M. Ida Gobbini, Michael Hanke, and Peter J.
  Ramadge.
\newblock A common, high-dimensional model of the representational space in
  human ventral temporal cortex.
\newblock \emph{Neuron}, 72\penalty0 (2):\penalty0 404–416, 2011.

\bibitem{Hebart_2023}
Martin~N Hebart, Oliver Contier, Lina Teichmann, Adam~H Rockter, Charles~Y
  Zheng, Alexis Kidder, Anna Corriveau, Maryam Vaziri-Pashkam, and Chris~I
  Baker.
\newblock Things-data, a multimodal collection of large-scale datasets for
  investigating object representations in human brain and behavior.
\newblock \emph{eLife}, 12:\penalty0 e82580, 2023.

\bibitem{NIPS1997_59f51fd6}
Tom Heskes.
\newblock {Selecting Weighting Factors in Logarithmic Opinion Pools}.
\newblock In \emph{Neural Information Processing Systems}, pages 266--272,
  1997.

\bibitem{hinton2015distillingknowledgeneuralnetwork}
Geoffrey Hinton, Oriol Vinyals, and Jeff Dean.
\newblock Distilling the knowledge in a neural network, 2015.

\bibitem{Huang_2026_CVPR}
Qunjie Huang and Weina Zhu.
\newblock Sattc: Structure-aware label-free test-time calibration for
  cross-subject eeg-to-image retrieval.
\newblock In \emph{Proceedings of the IEEE/CVF Conference on Computer Vision
  and Pattern Recognition (CVPR)}, pages 16887--16896, 2026.

\bibitem{Ignatiadis_2022}
Karolina Ignatiadis, Roberto Barumerli, Brigitta Tóth, and Robert Baumgartner.
\newblock Effects of individualized brain anatomies and eeg electrode positions
  on inferred activity of the primary auditory cortex.
\newblock \emph{Frontiers in Neuroinformatics}, Volume 16 - 2022, 2022.

\bibitem{jha2026harnessinguniversalgeometryembeddings}
Rishi Jha, Collin Zhang, Vitaly Shmatikov, and John Morris.
\newblock Harnessing the universal geometry of embeddings.
\newblock In \emph{Advances in Neural Information Processing Systems}, pages
  45963--45987, 2025.

\bibitem{johnson1998blind}
C.~R. Johnson, Philip Schniter, T. Endres, J.~D. Behm, Donald~R. Brown, and R.
  Casas.
\newblock Blind equalization using the constant modulus criterion: a review.
\newblock \emph{Proc. IEEE}, 86:\penalty0 1927--1950, 1998.

\bibitem{kaleh1994joint}
Ghassan~Kawas Kaleh and R. Vallet.
\newblock Joint parameter estimation and symbol detection for linear or
  nonlinear unknown channels.
\newblock \emph{IEEE Transactions on Communications}, 42\penalty0 (7):\penalty0
  2406–2413, 1994.

\bibitem{Kay_2008}
Kendrick~N. Kay, Thomas Naselaris, Ryan~J. Prenger, and Jack~L. Gallant.
\newblock Identifying natural images from human brain activity.
\newblock \emph{Nature}, 452\penalty0 (7185):\penalty0 352–355, 2008.

\bibitem{conneau2017word}
Guillaume Lample, Alexis Conneau, Marc'Aurelio Ranzato, Ludovic Denoyer, and
  Hervé Jégou.
\newblock {Word Translation Without Parallel Data}.
\newblock In \emph{International Conference on Learning Representations}, 2018.

\bibitem{lauinger2022blindequalizationchannelestimation}
Vincent Lauinger, Fred Buchali, and Laurent Schmalen.
\newblock Blind equalization and channel estimation in coherent optical
  communications using variational autoencoders.
\newblock \emph{IEEE Journal on Selected Areas in Communications}, 40\penalty0
  (9):\penalty0 2529–2539, 2022.

\bibitem{NEURIPS2024_ba5f1233}
Dongyang Li, Chen Wei, Shiying Li, Jiachen Zou, and Quanying Liu.
\newblock Visual decoding and reconstruction via eeg embeddings with guided
  diffusion.
\newblock In \emph{Advances in Neural Information Processing Systems}, pages
  102822--102864, 2024.

\bibitem{pmlr-v119-liang20a}
Jian Liang, Dapeng Hu, and Jiashi Feng.
\newblock {Do We Really Need to Access the Source Data? Source Hypothesis
  Transfer for Unsupervised Domain Adaptation}.
\newblock In \emph{International Conference on Machine Learning}, pages
  6028--6039, 2020.

\bibitem{loshchilov2019decoupled}
Ilya Loshchilov and Frank Hutter.
\newblock Decoupled weight decay regularization.
\newblock In \emph{International Conference on Learning Representations}, 2019.

\bibitem{Myronenko_2010}
Andriy Myronenko and Xubo Song.
\newblock Point set registration: Coherent point drift.
\newblock \emph{IEEE Transactions on Pattern Analysis and Machine
  Intelligence}, 32\penalty0 (12):\penalty0 2262–2275, 2010.

\bibitem{Nishimoto_2011}
Shinji Nishimoto, An T. Vu, Thomas Naselaris, Yuval Benjamini, Bin Yu, and
  Jack L. Gallant.
\newblock Reconstructing visual experiences from brain activity evoked by
  natural movies.
\newblock \emph{Current Biology}, 21\penalty0 (19):\penalty0 1641–1646, 2011.

\bibitem{Norberg_2013}
Joakim Norberg and Stefan Wiens.
\newblock Effects of attention manipulations on motivated attention to feared
  and nonfeared negative distracters in spider fear.
\newblock \emph{BMC Neuroscience}, 14\penalty0 (1):\penalty0 139, 2013.

\bibitem{proakis2008digital}
John~G. Proakis and Masoud Salehi.
\newblock \emph{Digital communications}.
\newblock McGraw-Hill, 5th ed edition, 2008.

\bibitem{pmlr-v139-radford21a}
Alec Radford, Jong~Wook Kim, Chris Hallacy, Aditya Ramesh, Gabriel Goh,
  Sandhini Agarwal, Girish Sastry, Amanda Askell, Pamela Mishkin, Jack Clark,
  Gretchen Krueger, and Ilya Sutskever.
\newblock Learning transferable visual models from natural language
  supervision.
\newblock In \emph{Proceedings of the 38th International Conference on Machine
  Learning}, pages 8748--8763, 2021.

\bibitem{pmlr-v267-rajabi25a}
Nona Rajabi, Antonio~H. Ribeiro, Miguel Vasco, Farzaneh Taleb, M{\aa}rten
  Bj\"{o}rkman, and Danica Kragic.
\newblock Human-aligned image models improve visual decoding from the brain.
\newblock In \emph{Proceedings of the 42nd International Conference on Machine
  Learning}, pages 51009--51038, 2025.

\bibitem{Ranzinger_2024_CVPR}
Mike Ranzinger, Greg Heinrich, Jan Kautz, and Pavlo Molchanov.
\newblock Am-radio: Agglomerative vision foundation model reduce all domains
  into one.
\newblock In \emph{Proceedings of the IEEE/CVF Conference on Computer Vision
  and Pattern Recognition (CVPR)}, pages 12490--12500, 2024.

\bibitem{Ravishankar_2013}
Saiprasad Ravishankar and Yoram Bresler.
\newblock Closed-form solutions within sparsifying transform learning.
\newblock In \emph{2013 IEEE International Conference on Acoustics, Speech and
  Signal Processing}, page 5378–5382, 2013.

\bibitem{Rombach_2022_CVPR}
Robin Rombach, Andreas Blattmann, Dominik Lorenz, Patrick Esser, and Bj\"orn
  Ommer.
\newblock High-resolution image synthesis with latent diffusion models.
\newblock In \emph{Proceedings of the IEEE/CVF Conference on Computer Vision
  and Pattern Recognition (CVPR)}, pages 10684--10695, 2022.

\bibitem{Schnaus_2025_CVPR}
Dominik Schnaus, Nikita Araslanov, and Daniel Cremers.
\newblock It's a (blind) match! towards vision-language correspondence without
  parallel data.
\newblock In \emph{Proceedings of the IEEE/CVF Conference on Computer Vision
  and Pattern Recognition (CVPR)}, pages 24983--24992, 2025.

\bibitem{pmlr-v235-scotti24a}
Paul~Steven Scotti, Mihir Tripathy, Cesar Torrico, Reese Kneeland, Tong Chen,
  Ashutosh Narang, Charan Santhirasegaran, Jonathan Xu, Thomas Naselaris,
  Kenneth~A. Norman, and Tanishq~Mathew Abraham.
\newblock {M}ind{E}ye2: Shared-subject models enable f{MRI}-to-image with 1
  hour of data.
\newblock In \emph{Proceedings of the 41st International Conference on Machine
  Learning}, pages 44038--44059, 2024.

\bibitem{pmlr-v267-shrestha25a}
Sagar Shrestha and Xiao Fu.
\newblock Diversified flow matching with translation identifiability.
\newblock In \emph{Proceedings of the 42nd International Conference on Machine
  Learning}, pages 55360--55378, 2025.

\bibitem{ICLR2024_d0865cbe}
Yonghao Song, Bingchuan Liu, Xiang Li, Nanlin Shi, Yijun Wang, and Xiaorong
  Gao.
\newblock Decoding natural images from eeg for object recognition.
\newblock In \emph{International Conference on Learning Representations}, pages
  47648--47665, 2024.

\bibitem{Tian_2024_CVPR}
Yonglong Tian, Lijie Fan, Kaifeng Chen, Dina Katabi, Dilip Krishnan, and
  Phillip Isola.
\newblock Learning vision from models rivals learning vision from data.
\newblock In \emph{Proceedings of the IEEE/CVF Conference on Computer Vision
  and Pattern Recognition (CVPR)}, pages 15887--15898, 2024.

\bibitem{tschannen2025siglip2multilingualvisionlanguage}
Michael Tschannen, Alexey Gritsenko, Xiao Wang, Muhammad~Ferjad Naeem, Ibrahim
  Alabdulmohsin, Nikhil Parthasarathy, Talfan Evans, Lucas Beyer, Ye Xia, Basil
  Mustafa, Olivier Hénaff, Jeremiah Harmsen, Andreas Steiner, and Xiaohua
  Zhai.
\newblock Siglip 2: Multilingual vision-language encoders with improved
  semantic understanding, localization, and dense features, 2025.

\bibitem{wang2021tent}
Dequan Wang, Evan Shelhamer, Shaoteng Liu, Bruno Olshausen, and Trevor Darrell.
\newblock Tent: Fully test-time adaptation by entropy minimization.
\newblock In \emph{International Conference on Learning Representations}, 2021.

\bibitem{ICLR2025_bbbd6d91}
Jiquan Wang, Sha Zhao, Zhiling Luo, Yangxuan Zhou, Haiteng Jiang, Shijian Li,
  Tao Li, and Gang Pan.
\newblock Cbramod: A criss-cross brain foundation model for eeg decoding.
\newblock In \emph{International Conference on Learning Representations}, pages
  75310--75346, 2025.

\bibitem{Wu_2025_CVPR}
Haitao Wu, Qing Li, Changqing Zhang, Zhen He, and Xiaomin Ying.
\newblock Bridging the vision-brain gap with an uncertainty-aware blur prior.
\newblock In \emph{Proceedings of the IEEE/CVF Conference on Computer Vision
  and Pattern Recognition (CVPR)}, pages 2246--2257, 2025.

\bibitem{xu2025alljoined16mmilliontrialeegimagedataset}
Jonathan Xu, Ugo~Bruzadin Nunes, Wangshu Jiang, Samuel Ryther, Jordan Pringle,
  Paul~S. Scotti, Arnaud Delorme, and Reese Kneeland.
\newblock Alljoined-1.6m: A million-trial eeg-image dataset for evaluating
  affordable brain-computer interfaces, 2025.

\bibitem{ICLR2026_c5506f15}
Jiawen Zheng, Haonan Jia, MING LI, Yuhui Zheng, Yufeng Zeng, Yang Gao, and Chen
  Liang.
\newblock Learning brain representation with hierarchical visual embeddings.
\newblock In \emph{International Conference on Learning Representations}, pages
  121474--121496, 2026.

\end{thebibliography}
}
\end{document}